%% file: manuscript.tex
\documentclass[10pt]{article}
\usepackage{iclr2026_conference,times}
\usepackage[T1]{fontenc}
\usepackage{lmodern,microtype,amsmath,amssymb,booktabs,xcolor,graphicx}
\usepackage{longtable,float,tikz}
\usepackage[hidelinks]{hyperref}
\title{Matched Activations, Matched Scores,\\Different Clamp Effects}
\hypersetup{pdftitle={Matched Activations, Matched Scores, Different Clamp Effects},pdfauthor={Alireza Bagheri}}
\iclrfinalcopy
\author{Alireza Bagheri\\\normalfont Independent Researcher}
\date{}
\begin{document}
\maketitle
\fancyhead{}
\renewcommand{\headrulewidth}{0pt}
\begin{abstract}
Matching a neuron's activation and an output score need not preserve the effect of intervening on that neuron. A neural clamp replaces a neuron's activation with a prescribed value. In frozen language models, we optimize continuous prompt embeddings to match the edited prompt's unclamped neuron activation and answer-versus-foil score to those of the target-clamped original prompt. We evaluate both prompts under shared clamps at the original prompt's native activation and the target activation. These evaluations reveal that baseline score offsets can cancel changes in clamp effect. Among held-out joint matches from activation-and-score optimization, target-clamped scores agreed within tolerance despite clamp-effect discrepancies exceeding 20\% of the reference effect magnitude in 18 of 29 Qwen3-4B and 44 of 59 SmolLM3-3B conditions. We introduce causal fidelity-aware steering (CFAS), a predictor--corrector approach combining activation-matching updates with corrections to baseline score and clamp-effect discrepancies. Under a shared model-call ceiling, its offset-and-interaction variant increased the fraction of qualified conditions satisfying activation matching, unclamped-score matching, and controlled fidelity over tuned weighted-loss optimization by approximately 35 percentage points in Qwen3-4B and 17 in SmolLM3-3B. Evidence for the SmolLM3 gain weakened under sentiment-topic clustering. In both models, this variant achieved the lowest median centered root mean square response error among the evaluated methods at additional clamp values excluded from optimization. Yet close scalar response agreement could coexist with substantial next-token distribution discrepancies.
\end{abstract}

\section{Introduction}
Input optimization can reproduce selected neural activations without directly intervening on them \citep{sabour2016,feather2023}. Yet input edits can change the context in which a neuron influences the output. Matching activation and score may therefore fail to preserve the effect of an intervention. We investigate this possibility using continuous prompt embedding edits in frozen language models. In our experiments, a clamp directly sets a selected multilayer perceptron (MLP) neuron's activation at the last prompt token to a prescribed value during a forward pass.

Figure~\ref{fig:cancel} illustrates the problem using a selected held-out SmolLM3-3B sentiment example. The score is the log-probability difference between two complete candidate answers (answer and foil). The target clamp uses a prescribed activation, while the baseline clamp uses the original prompt's unclamped activation. Without clamping, an activation-and-score matching (AM-B) edit matches the activation and score of the target-clamped original within tolerance. Under shared clamps, the edited prompt's score is 0.336 nats lower at baseline, but its clamp-induced score change is 0.344 nats larger. These discrepancies nearly cancel, leaving a target-score difference of only 0.008 nats despite a substantial change in clamp effect.

Prior work has documented several forms of disagreement between internal activations, intervention effects, and behavioral scores. Suppressing an internal readout need not reduce its associated behavioral score \citep{mody2026}. Causal interventions can reveal dormant pathways and divergent representations \citep{makelov2024,grant2026}, while opposing contributions can inflate learned subspace intervention effects \citep{tanyel2026}. Whereas activation interventions can imitate prompting \citep{heyman2026}, we study the complementary problem of optimizing inputs while holding the intervention coordinate and clamp values fixed. Using a standard additive interaction contrast \citep{vanderweele2014}, we define \emph{causal fidelity} as agreement in both the baseline-clamped score and the score change from baseline to target. This concerns a specified scalar response, not equivalence of computational mechanisms.

On qualified held-out conditions in Qwen3-4B and SmolLM3-3B, we show that activation-and-score matching can conceal substantial changes in clamp effect. We introduce causal fidelity-aware steering (CFAS), a predictor--corrector approach combining projected activation updates with corrective updates designed to reduce baseline score and clamp-effect discrepancies. Under a shared model-call ceiling, its offset-and-interaction variant (CFAS-OI) achieves more strict successes and lower median centered response error at additional clamp values than tuned weighted-loss optimization targeting the same discrepancies. Nevertheless, close scalar response agreement can coexist with substantial disagreement in individual candidate responses and next-token distributions.

\input{CFAS_Figure_1_Train.tex}

\section{Measuring Causal Fidelity}
\label{sec:measurement}
We evaluate original and edited prompts under shared baseline and target clamps to distinguish score agreement from clamp-effect agreement.

\textbf{Intervention setup.} Let $\mathbf e\in\mathbb R^n$ denote the concatenated prompt embeddings, with $\mathbf e_0$ representing the original prompt and $\mathbf e'$ the evaluated edit. During optimization, $\mathbf e$ denotes the current iterate.

Let $a_{\rm p}(\mathbf e)$ denote the unclamped activation of a selected MLP coordinate immediately before down-projection, evaluated at the last token of the prompt-only input. Clamping replaces the activation at the same coordinate and prompt position with $a$ in every scoring branch. The baseline is the original prompt's unclamped activation, $a_0=a_{\rm p}(\mathbf e_0)$. The target $a^*$ is the realized clamp value after rounding to 16-bit floating-point precision (FP16), with $\Delta a=a^*-a_0\ne0$. Model weights and candidate continuations remain fixed.

For each candidate $j\in\{\mathrm{ans},\mathrm{foil}\}$, let $\ell_j(\mathbf e,a)$ denote the sum of its teacher-forced token log probabilities under clamp value $a$. The controlled score is the answer-versus-foil log-probability difference:
\[
 s(\mathbf e,a)=\ell_{\rm ans}(\mathbf e,a)-\ell_{\rm foil}(\mathbf e,a).
\]
The native score $s_{\rm nat}(\mathbf e)$ uses the same scoring rule without clamping. All logarithms are natural, and scores are measured in nats.
Table~\ref{tab:score-notation} summarizes the score notation used throughout the paper.

\begin{table}[!t]\centering
\caption{Score notation for the original and edited prompts with and without shared clamps.}
\label{tab:score-notation}
\begin{tabular}{lccc}\toprule
Prompt & Baseline clamp $a_0$ & Target clamp $a^*$ & No clamp\\\midrule
Original & $A=s(\mathbf e_0,a_0)$ & $B=s(\mathbf e_0,a^*)$ & $N_0=s_{\rm nat}(\mathbf e_0)$\\
Edited & $D=s(\mathbf e',a_0)$ & $C=s(\mathbf e',a^*)$ & $N=s_{\rm nat}(\mathbf e')$\\\bottomrule
\end{tabular}
\end{table}
For qualified references, we verify at the recorded precision that clamping the original prompt at its native activation preserves its score, so $A=N_0$. The reference clamp effect is $\tau_{\rm ref}=B-A$.

\textbf{Cancellation and causal fidelity.} The reference clamp effect is $B-A$, while the edited prompt's clamp effect is $C-D$. We distinguish two discrepancies: the \emph{baseline offset} $O_0$, which measures the score difference at the shared baseline clamp, and the \emph{interaction} $I$, which measures the difference between the two clamp effects \citep{vanderweele2014}:
\begin{align}
 O_0&=D-A, & I&=(C-D)-(B-A).
\end{align}
The score difference under the shared target clamp is
\[
 R=C-B=O_0+I.
\]
A small target-score difference can arise either because both discrepancies are small or because large discrepancies have opposite signs and nearly cancel, as in Figure~\ref{fig:cancel}.

Even exact activation and native-score matching need not preserve clamp effects. Suppose the edited prompt realizes activation $a^*$ in every scored branch. Under deterministic evaluation, if replacing an activation with its existing value leaves the computation unchanged, then $C=N$. Exact native-score matching gives $N=B$. Consequently,
\[
 R=0,\qquad I=-O_0.
\]
Thus, exact matching requires the two discrepancies to cancel but does not require either to vanish. We measure controlled fidelity using the combined discrepancy $M=|O_0|+|I|$. By the triangle inequality, $|R|\leq M$. Thus, controlling $M$ bounds the target-score discrepancy, whereas the cancellation identity alone provides no upper bound on either individual discrepancy from target-score agreement.

During optimization, $D(\mathbf e)=s(\mathbf e,a_0)$, $C(\mathbf e)=s(\mathbf e,a^*)$, and $N(\mathbf e)=s_{\rm nat}(\mathbf e)$. The contrasts $O_0(\mathbf e)$ and $I(\mathbf e)$ inherit this dependence. Original scores remain fixed.

\textbf{Success criteria.} All three success criteria require a valid evaluation and a realized relative embedding change $\rho(\mathbf e')=\|\mathbf e'-\mathbf e_0\|_2/\|\mathbf e_0\|_2\leq0.10$, where $\|\cdot\|_2$ is the Euclidean norm. Reference qualification requires, among other checks, a reference clamp effect of magnitude $|\tau_{\rm ref}|\geq0.5$ nats (Section~\ref{sec:qualification}). This keeps the denominator of the normalized score errors away from zero.

Let $\mathcal B$ index the prompt-only input and the teacher-forced inputs with a nonempty answer or foil prefix. For branch $b\in\mathcal B$, $a_b(\mathbf e)$ is the unclamped activation at the same coordinate and prompt-token position. With activation tolerance $\epsilon_a=\max(0.01,0.01|\Delta a|)$, the normalized errors are
\[
 r_a=\frac{\max_{b\in\mathcal B}|a_b(\mathbf e')-a^*|}{\epsilon_a},\qquad
 r_s=\frac{|N-B|}{|\tau_{\rm ref}|},\qquad
 r_c=\frac{M}{|\tau_{\rm ref}|}.
\]
The activation error $r_a$ measures the largest activation discrepancy across scoring branches relative to the activation tolerance. The native-score error $r_s$ measures agreement with the reference target score without clamping the edited prompt. The controlled error $r_c$ penalizes both the baseline offset and the change in clamp effect without allowing cancellation between them.

An activation match requires $r_a\leq1$. Joint success additionally requires $r_s<0.20$. Strict success further requires $r_c\leq0.20$.
For comparison, the target-only check passes when $r_t=|R|/|\tau_{\rm ref}|<0.20$. Although $r_t\leq r_c$, the target-only diagnostic permits cancellation between the two discrepancies.

\subsection{Replay and Output Agreement}
\label{sec:replay-metrics}
To assess fidelity beyond the optimization endpoints, we hold the optimized embedding fixed and evaluate both prompts under additional shared clamp values excluded from optimization. We compare baseline-centered score changes:
\[
 d(a)=[s(\mathbf e',a)-s(\mathbf e',a_0)]-[s(\mathbf e_0,a)-s(\mathbf e_0,a_0)].
\]
By construction, $d(a_0)=0$ and $d(a^*)=I$. The score difference at any shared clamp value is
\[
 s(\mathbf e',a)-s(\mathbf e_0,a)=O_0+d(a).
\]
This extends the endpoint cancellation identity to additional clamp values.

For the nonempty set $\mathcal A$ of retained replay values, we report the baseline-centered root mean square error (RMSE):
\[
 \operatorname{RMSE}_{\mathcal A}(d)=\sqrt{\frac{1}{|\mathcal A|}\sum_{a\in\mathcal A}d(a)^2}.
\]
We also report normalized replay interference, which combines the magnitude of the baseline offset with the mean absolute response discrepancy:
\[
 r_{\mathcal A}=\frac{|O_0|+\frac{1}{|\mathcal A|}\sum_{a\in\mathcal A}|d(a)|}{|\tau_{\rm ref}|}.
\]
Centered RMSE measures agreement in clamp-induced score changes, whereas normalized replay interference also accounts for baseline score disagreement. Both metrics summarize agreement over the retained replay values and do not guarantee agreement at every clamp value or throughout a continuous interval.

Replay retention is the fraction of strict endpoint successes that also satisfy the aggregate replay criterion $r_{\mathcal A}\leq0.20$. It is undefined when there are no strict endpoint successes.

To examine whether scalar response agreement extends to broader output agreement, we analyze individual answer and foil responses post hoc and report Jensen--Shannon (JS) divergence between full next-token distributions immediately following the original and edited prompts under shared clamps (Appendix~\ref{app:replay-disagreement}).

\section{Methods}
\label{sec:cfas}
\label{sec:design}
\paragraph{Models, prompts, and targets.}
We use two frozen language models, Qwen3-4B \citep{qwen3modelcard} and SmolLM3-3B \citep{smollm3modelcard}, and the same 150 prompts for both models. The prompts cover parity, capital recall, and sentiment and are partitioned into four disjoint, task-balanced splits: 60 reference, 30 discovery, 30 development, and 30 held-out prompts. Reference prompts establish activation quantiles, discovery prompts rank coordinates, and development prompts verify clamp effects and guide coordinate and target selection. We select six neurons per model, each with one or two target values, yielding 12 neuron--target pairs in Qwen and 10 in SmolLM3. Each pair is evaluated with ten held-out prompts from the corresponding task, yielding 120 and 100 candidate conditions, respectively (Appendix~\ref{app:dataset}).

\paragraph{Reference qualification.}
\label{sec:qualification}
Before held-out optimization, we verify through reference-only evaluation that both clamps are realized exactly across scoring branches at recorded precision. Reference qualification also requires exact equality between baseline-clamped and unclamped score records and next-token distributions, recovery after clamp removal, and consistency between token-ID and embedding-input evaluations. Distinct baseline and target values must lie within the pooled empirical reference range, with $|\tau_{\rm ref}|\geq0.5$ nats (Appendix~\ref{app:qualification}). All four methods are evaluated on the same qualified conditions within each model: 51 of 120 in Qwen and 70 of 100 in SmolLM3, yielding 484 primary attempts.

\paragraph{Search methods.}
All four methods use the prompt-only activation loss
\[
\mathcal L_a(\mathbf e)=\frac{(a_{\rm p}(\mathbf e)-a^*)^2}{2(\Delta a)^2}.
\]
This loss is normalized by the squared target displacement, whereas the reported activation error is normalized by the activation tolerance and evaluated across all scoring branches.

Activation matching (AM) minimizes $\mathcal L_a$ alone. Activation-and-score matching (AM-B) additionally penalizes native-score discrepancies from $B$, whereas offset-and-interaction weighted loss (WL-OI) penalizes the baseline offset and interaction. CFAS instead uses projected predictor--corrector updates; we evaluate its offset-and-interaction variant (CFAS-OI).

AM-B and WL-OI use controlled diagnostics for trial acceptance, checkpoint selection, and stopping. Internally valid trials that achieve provisional strict success can be accepted even without improvement in the search objective. Reporting requires the shared audit (Appendix~\ref{app:calibration}).

We refer to the vector containing the baseline offset and interaction as the controlled residual, $\mathbf c_{\rm OI}(\mathbf e)=(O_0(\mathbf e),I(\mathbf e))^\top$. Both WL-OI and CFAS-OI target this vector. With penalty weight $\lambda>0$, WL-OI uses the objective
\[
 \mathcal L_a(\mathbf e)+\frac{\lambda}{2|\tau_{\rm ref}|^2}\|\mathbf c_{\rm OI}(\mathbf e)\|_2^2.
\]

\paragraph{Causal fidelity-aware steering.}
CFAS separates activation matching from residual reduction. Assuming differentiability of the activation and residual at the current embedding, the predictor seeks to reduce activation loss while preserving the controlled residual to first order. The corrector seeks to reduce the linearized residual norm while preserving the prompt-only activation to first order.

At the current iterate $\mathbf e$, let $\mathbf g=\nabla_{\mathbf e}a_{\rm p}(\mathbf e)$ be the column gradient and define the residual Jacobian
\[
\mathbf J=\begin{bmatrix}(\nabla_{\mathbf e}O_0(\mathbf e))^\top\\(\nabla_{\mathbf e}I(\mathbf e))^\top\end{bmatrix}\in\mathbb R^{2\times n}.
\]
Let $\mathbf P$ and $\mathbf Q$ be the orthogonal projectors onto the null spaces of $\mathbf J$ and $\mathbf g^\top$, respectively. With $\dagger$ denoting the Moore--Penrose pseudoinverse, the ideal directions are
\begin{equation}
 \mathbf v_p=-\mathbf P\nabla_{\mathbf e}\mathcal L_a, \label{eq:predictor}
\end{equation}
\begin{equation}
 \mathbf v_c=-(\mathbf J\mathbf Q)^\dagger\mathbf c_{\rm OI}(\mathbf e). \label{eq:corrector}
\end{equation}
The corrector gives the minimum-norm least-squares solution for reducing the linearized residual subject to the first-order activation constraint.

If the residual remains nonzero, the corrector recomputes derivatives even when no predictor trial has been accepted. Finite trials use truncated solves, backtracking, norm projection, and FP16 rounding, subject to the realized norm bound. Predictor trials are accepted only if they reduce the measured prompt-only activation error. Corrector trials must reduce the measured Euclidean residual norm while keeping the prompt-only activation error at or below the larger of its pre-correction value and $\epsilon_a$.

The Euclidean residual norm serves as a search surrogate for the controlled fidelity criterion. The first-order properties of the ideal directions do not establish convergence of the finite, rounded optimization procedure. Appendices~\ref{app:geometry} and \ref{app:cfas} give the derivations and implementation details.

\paragraph{Calibration, budget, and verification.}
Targets and method configurations selected during development were frozen before held-out reference evaluation. For SmolLM3, we used staged baseline tuning and variant selection, retaining the original CFAS-OI (Appendix~\ref{app:calibration}).

All primary attempts use initialization seed 17 and a ceiling of 480 model calls. Each reserved forward or backward call costs one model-call unit, including calls for partial forwards, rejected trials, and audits. Reference preparation and replay are accounted for separately, and CPU solver work is excluded from the model-call count. The common ceiling does not equalize runtime, floating-point operation counts, or cumulative calibration expenditure, nor does it establish hyperparameter optimality.

The shared audit ranks checkpoints with valid audits completed within budget, prioritizing strict success, followed by joint success, activation matching, and unmatched status. Initializations, accepted iterates, and rejected trials are all eligible. The audit determines strict success independently of internal stopping, and every qualified condition enters the denominator (Appendices~\ref{app:calibration} and~\ref{app:heldout}).

\paragraph{Statistical inference.}
We weight qualified conditions equally within each model, treating coordinates and targets as fixed. We compute marginal 95\% percentile confidence intervals (CIs) using 10,000 task-stratified prompt-cluster bootstrap replicates, retaining all associated paired outcomes.

For the two primary paired comparisons of strict success, we use one-sided prompt-level Monte Carlo sign-flip tests with 100,000 replicates and Holm correction within each model. These tests assume joint sign-invariance of the prompt-level differences, which is stronger than equality of expected success rates. We additionally assess sensitivity to grouping paired sentiment prompts by topic (Appendix~\ref{app:heldout}).

\paragraph{Replay protocol.}
We evaluate the selected embedding from every valid primary attempt under additional shared clamps, including attempts that fail the endpoint criteria, without further optimization. Candidate clamp values comprise the 5th, 25th, 75th, and 95th reference percentiles and points at 25\%, 50\%, and 75\% of the displacement from baseline to target. After FP16 rounding, we exclude duplicates, endpoints, nonfinite values, and values outside the empirical reference range. We classify retained values within the endpoint interval as interpolation and those outside it as extrapolation (Appendix~\ref{app:replay}).

\section{Results}
\label{sec:independent}

We address five research questions (RQs). We quantify controlled fidelity failures among activation and activation-and-score matches (RQ1), compare strict success rates between WL-OI and AM-B (RQ2) and between CFAS-OI and WL-OI (RQ3), examine disagreement among fidelity measures (RQ4), and assess the association between endpoint interaction and replay error (RQ5). Appendix~\ref{app:heldout} defines the corresponding estimands and statistical procedures.

\subsection{Activation and Score Matching Can Conceal Clamp-Effect Changes}

Agreement in both activation and native score frequently coexisted
with failures of controlled fidelity. Among AM-B joint successes
on qualified held-out conditions, 20 of 29 in Qwen failed the
controlled fidelity check (69.0\%, 95\% CI 54.5--84.2\%).
The corresponding count in SmolLM3 was 48 of 59
(81.4\%, 95\% CI 71.7--91.1\%).

Evaluating only target-clamped score agreement failed to detect 19 of these 20 controlled fidelity failures in Qwen and 46 of 48 in SmolLM3. In 18 of 29 Qwen and 44 of 59 SmolLM3 joint successes, target-clamped scores agreed within tolerance despite clamp-effect discrepancies exceeding 20\% of the reference clamp-effect magnitude. In every AM-B joint success that failed controlled fidelity, the baseline offset and interaction had opposite signs. Thus, agreement at the target clamp is insufficient to establish agreement in clamp effect.

Controlled fidelity failures remained frequent when the error cutoff was relaxed to 0.30: 16 of 29 Qwen and 46 of 59 SmolLM3 joint successes still failed. This sensitivity analysis reclassifies the same selected checkpoints without further optimization (Table~\ref{tab:cutoff-sensitivity}).

\begin{table}[!t]\centering\small
\caption{Primary held-out outcomes for 51 Qwen and 70 SmolLM3 qualified conditions per method. All 484 attempts yielded valid evaluations. Match denotes activation matching. Joint success additionally requires native-score agreement, and strict success further requires controlled fidelity. Errors and model-call units are medians over all primary attempts, including failures.}
\label{tab:heldout}
\begin{tabular}{llrrrrrrr}\toprule
Model & Method & Match & Joint & Strict & $r_a$ & $r_s$ & $r_c$ & \shortstack{Model-call\\units}\\\midrule
Qwen & AM & 28 & 0 & 0 & 0.972 & 2.167 & 2.540 & 287\\
 & AM-B & 33 & 29 & 9 & 0.655 & 0.169 & 0.533 & 396\\
 & WL-OI & 30 & 27 & 10 & 0.828 & 0.195 & 0.481 & 476\\
 & CFAS-OI & 28 & 28 & \textbf{28} & 0.846 & 0.060 & 0.051 & 428\\\midrule
SmolLM3 & AM & 67 & 5 & 0 & 0.623 & 2.489 & 3.526 & 50\\
 & AM-B & 67 & 59 & 11 & 0.357 & 0.149 & 1.196 & 248\\
 & WL-OI & 63 & 53 & 36 & 0.446 & 0.153 & 0.197 & 396\\
 & CFAS-OI & 53 & 48 & \textbf{48} & 0.773 & 0.017 & 0.021 & 160\\\bottomrule
\end{tabular}\end{table}

\subsection{Improving Causal Fidelity Under a Shared Model-Call Ceiling}
\label{sec:mitigation}
\textbf{Weighted-loss comparison.} Table~\ref{tab:heldout} summarizes the primary held-out outcomes. Compared with AM-B, WL-OI achieved a higher strict-success rate in SmolLM3. The success rate increased from 11 of 70 (15.7\%) to 36 of 70 (51.4\%), a gain of 35.7 percentage points (95\% CI 25.7--45.5). The estimated gain in Qwen was 2.0 percentage points (95\% CI $-6.1$--9.8), leaving the comparison statistically inconclusive.

\textbf{Predictor--corrector optimization.} Under the shared model-call ceiling, CFAS-OI achieved more strict successes than WL-OI in both models. In Qwen, strict success increased from 10 of 51 (19.6\%) to 28 of 51 (54.9\%), a gain of 35.3 percentage points (95\% CI 20.0--49.0). In SmolLM3, it increased from 36 of 70 (51.4\%) to 48 of 70 (68.6\%), a gain of 17.1 percentage points (95\% CI 2.8--31.5). The prespecified paired tests supported both gains (Holm-adjusted one-sided $p=0.006$ and $p=0.028$, respectively). Grouping sentiment prompts by topic preserved statistical support for Qwen ($p=0.009$) but weakened the evidence for SmolLM3 ($p=0.059$).

Although CFAS-OI achieved fewer activation matches than WL-OI in both models, every CFAS-OI joint success also satisfied the controlled fidelity criterion. Gains were concentrated in parity and sentiment, whereas WL-OI achieved more strict successes on the small capital-recall subsets. Excluding any one selected coordinate and its associated targets left both aggregate gains positive, with minimum gains of 13.5 percentage points in Qwen and 5.7 in SmolLM3.

CFAS-OI achieved more strict successes than WL-OI at each of the five evaluated controlled-error cutoffs from 0.10 to 0.30, with the same checkpoints reclassified and all other criteria held fixed (Appendix~\ref{app:heldout}).

\begin{figure}[!t]
\centering\includegraphics[width=\linewidth]{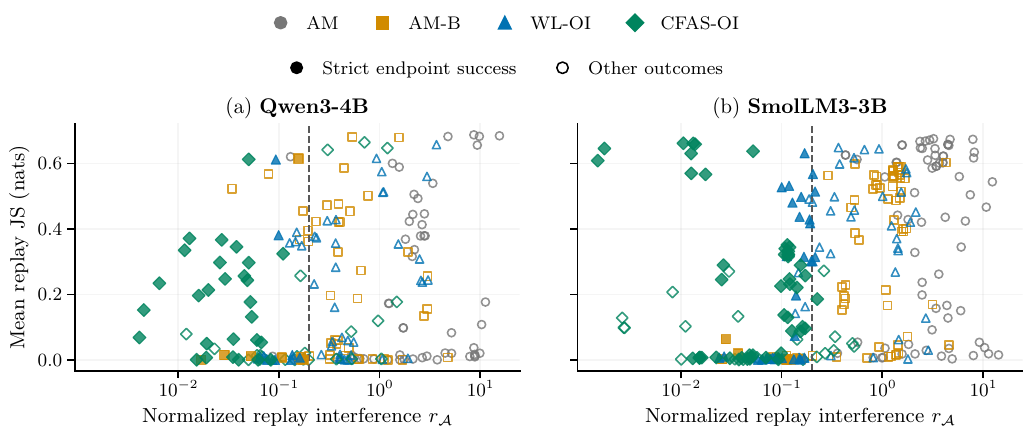}
\caption{\textbf{Close scalar response agreement can coexist with substantial next-token distribution disagreement.} Each point represents a primary replay record (204 for Qwen and 280 for SmolLM3). The horizontal axis shows normalized replay interference ($r_{\mathcal A}$), and the vertical axis shows mean same-clamp next-token Jensen--Shannon (JS) divergence in nats. Colors and marker shapes distinguish methods. Filled markers denote strict endpoint successes, and hollow markers denote all other outcomes. The horizontal axis uses a symmetric-log scale with a linear region below 0.01. The vertical reference line at $r_{\mathcal A}=0.20$ marks the aggregate replay threshold. No JS threshold is assumed.}\label{fig:disagreement}
\end{figure}

\subsection{Fidelity at Additional Clamp Values}
Improvements in scalar response agreement were also evident at clamp values excluded from optimization. Across all valid attempts, including endpoint failures, CFAS-OI achieved the lowest median centered replay RMSE among the four evaluated methods (Table~\ref{tab:heldreplayfull}). Relative to WL-OI, median RMSE decreased from 0.110 to 0.018 nats in Qwen and from 0.197 to 0.025 nats in SmolLM3. CFAS-OI achieved lower RMSE on 45 of 51 Qwen and 62 of 70 SmolLM3 paired conditions.

Most strict endpoint successes also satisfied the aggregate replay criterion. Across methods, 47 of 47 Qwen and 90 of 95 SmolLM3 strict successes also satisfied the normalized replay interference cutoff of 0.20. For CFAS-OI, the corresponding counts were 28 of 28 and 47 of 48. The five SmolLM3 exceptions show that strict endpoint success does not guarantee aggregate replay fidelity. Moreover, aggregate replay success does not guarantee agreement at every evaluated clamp value (Appendix~\ref{app:replay}).

Absolute endpoint interaction and centered replay RMSE were positively associated, with Spearman correlations of 0.935 in Qwen and 0.892 in SmolLM3 across all attempts, and 0.656 and 0.435 among strict successes, respectively. These descriptive correlations pool methods and involve metrics that share baseline scores and embeddings (Appendix~\ref{sec:replay-association}).

\subsection{Scalar Fidelity Does Not Imply Broader Output Agreement}

Improved scalar response agreement did not consistently translate into closer agreement between next-token distributions. Compared with WL-OI, CFAS-OI achieved lower replay interference but higher mean JS divergence in 15 of 51 Qwen and 24 of 70 SmolLM3 paired conditions. Higher replay interference but lower mean JS divergence occurred in five and three conditions, respectively.

Substantial output disagreement could persist even among strict CFAS-OI successes. One Qwen solution had replay interference of 0.050 but mean JS divergence of 0.612 nats (Figure~\ref{fig:disagreement}). A post hoc SmolLM3 example had a centered contrast mean absolute error (MAE) of 0.018 nats, despite centered answer and foil response MAEs of 3.383 and 3.370 nats, respectively. Its replay interference was 0.003, yet mean JS was 0.646 nats (Appendix~\ref{app:replay-disagreement}). Thus, contrast agreement does not establish agreement in individual candidate responses or next-token distributions.

\section{Discussion and Conclusion}
Agreement at the target clamp can conceal substantial changes in clamp effect. We therefore recommend evaluating original and edited inputs under shared clamps and reporting baseline offsets and clamp-effect discrepancies separately, alongside activation and native-score agreement. Under a shared model-call ceiling, CFAS-OI achieved more strict successes and lower median centered replay RMSE than WL-OI. Gains varied across tasks and coordinates, and evidence for the SmolLM3 gain weakened under sentiment-topic clustering. Matched optimizer ablations, broader baseline calibration, particularly for Qwen, and direct measurements of runtime and floating-point operation counts would strengthen the comparison of complete optimization procedures.

Our findings concern qualified conditions in two frozen language models, three tasks, selected MLP neurons, reference clamp-effect magnitudes of at least 0.5 nats, and continuous embedding edits. They do not establish the prevalence of cancellation across arbitrary interventions. The primary evaluation uses one initialization seed, with additional seed evaluations limited to a prespecified Qwen subset. The embedding norm constraint guarantees neither realizable token sequences nor preservation of linguistic meaning. Strict endpoint success does not guarantee aggregate replay fidelity, and aggregate replay fidelity does not guarantee agreement at every evaluated clamp value or throughout a continuous interval.

Future work should extend the evaluation across models, tasks, intervention types, and initialization seeds, investigate discrete prompt edits, and identify the computational pathways responsible for the observed discrepancies. More broadly, matching an internal activation, matching a scalar output score, and preserving an intervention response are distinct objectives. Agreement on the first two does not establish the third, and even close scalar response agreement does not establish broader behavioral or mechanistic equivalence.

\section*{AI-use disclosure}
Generative artificial intelligence (AI) tools were used to assist with drafting and editing portions of the manuscript, including improvements to clarity, wording, framing, and presentation. AI tools were not used to autonomously conduct experiments, generate synthetic datasets, or prove mathematical claims. All AI-assisted text was reviewed and revised by the author, who takes responsibility for the final content of the submission.

\begingroup
\raggedright
\bibliographystyle{iclr2026_conference}
\bibliography{references}
\endgroup
\clearpage
\appendix
\section*{Supplementary Material}
\pdfbookmark[0]{Supplementary Material}{supplement}
Appendix~\ref{app:geometry} derives the cancellation measure and the CFAS update directions. Appendices~\ref{app:qualification}--\ref{app:development} describe reference qualification, target selection, implementation, calibration, and development experiments. Appendices~\ref{app:replay}--\ref{app:heldout} report the full replay and held-out results. Appendix~\ref{app:related} discusses related work.

\section{Mathematical Derivations and Local Geometry}
\label{app:geometry}
This appendix derives cancellation, local CFAS directions, and numerical truncation bounds.

\subsection{Cancellation}\label{app:cancellation}
For $R=O_0+I$, let $M=|O_0|+|I|$ and define the cancellation magnitude $K=M-|R|$. When $O_0I<0$,
\[
 |R|=\bigl||O_0|-|I|\bigr|,\qquad K=2\min(|O_0|,|I|).
\]
Otherwise $K=0$. Thus $0\leq K\leq M$. For $M>0$, the cancellation fraction $\eta_{\rm cancel}=K/M\in[0,1]$ measures the proportion of the combined discrepancy concealed by cancellation. It is undefined at $M=0$.

Figure~\ref{fig:cancel} illustrates a held-out SmolLM3-3B sentiment condition (prompt \texttt{sentiment-42}, layer 34, coordinate 8193, target q75). We selected the condition with the largest AM-B cancellation fraction among held-out sentiment conditions in which AM-B achieved joint success and passed the target-only check but failed controlled fidelity, while CFAS-OI achieved strict success.
AM-B yielded $O_0=-0.336$, $I=0.344$, and $R=0.008$ nats (98.9\% cancellation). CFAS-OI yielded $O_0=0.016$ nats and $I=0$ at recorded precision. For a reference-effect magnitude of $0.922$ nats, the corresponding normalized controlled errors were $0.737$ and $0.017$. Despite its larger target-clamped score discrepancy, CFAS-OI achieved substantially lower controlled error. All reported values are rounded from the recorded measurements.

\subsection{Local Approximation}
At the current embedding $\mathbf e$, let $\mathbf g=\nabla_{\mathbf e}a_{\rm p}(\mathbf e)$ and let $\mathbf J\in\mathbb R^{k\times n}$ denote the Jacobian of the residual function $\mathbf c:\mathbb R^n\to\mathbb R^k$ ($k=2$ for $\mathbf c_{\rm OI}$, $k=1$ for $\mathbf c(\mathbf e)=[O_0(\mathbf e)]$). The identity matrices are $\operatorname{Id}_n$ and $\operatorname{Id}_k$. $\|\cdot\|_2$ denotes Euclidean or spectral norm as appropriate. Assuming both functions are differentiable at $\mathbf e$, as $\mathbf v\to\mathbf0$,
\begin{align*}
a_{\rm p}(\mathbf e+\mathbf v)&=a_{\rm p}(\mathbf e)+\mathbf g^\top\mathbf v+o(\|\mathbf v\|_2),\\
\mathbf c(\mathbf e+\mathbf v)&=\mathbf c(\mathbf e)+\mathbf J\mathbf v+o(\|\mathbf v\|_2).
\end{align*}
For notational simplicity, we write $\mathbf c=\mathbf c(\mathbf e)$ at the current iterate. These expansions characterize the ideal local geometry in continuous embedding space. In practice, automatic differentiation through finite-precision model execution provides numerical gradients. Global norm projection and FP16 rounding can alter trial displacements. Acceptance therefore depends on measured outcomes.

\subsection{Predictor}
The residual null-space projector $\mathbf P=\operatorname{Id}_n-\mathbf J^\dagger\mathbf J$ is symmetric and idempotent, with $\mathbf J\mathbf P=\mathbf0$. The predictor $\mathbf v_p=-\mathbf P\nabla_{\mathbf e}\mathcal L_a$ (Eq.~\eqref{eq:predictor}) preserves the residual to first order and satisfies
\[
 (\nabla_{\mathbf e}\mathcal L_a)^\top\mathbf v_p
 =-\|\mathbf P\nabla_{\mathbf e}\mathcal L_a\|_2^2.
\]
Strict first-order descent in the null space is possible exactly when the projected loss gradient is nonzero. To characterize local activation reachability, note that $\mathbf P\mathbf v=\mathbf v$ whenever $\mathbf J\mathbf v=\mathbf0$. Thus, for $\beta\geq0$, Cauchy--Schwarz gives
\[
 \max_{\mathbf J\mathbf v=\mathbf 0,\;\|\mathbf v\|_2\leq\beta}\mathbf g^\top\mathbf v
 =\beta\|\mathbf P\mathbf g\|_2.
\]
If $\mathbf P\mathbf g\ne\mathbf0$, the displacement $\beta\mathbf P\mathbf g/\|\mathbf P\mathbf g\|_2$ attains the maximum. Otherwise the maximum is zero. By symmetry the minimum signed change is $-\beta\|\mathbf P\mathbf g\|_2$. The local radius $\beta$ is distinct from the global bound measured from the original embedding.

For $\mathbf g\ne\mathbf0$, define the retained activation-gradient norm ratio $\kappa=\|\mathbf P\mathbf g\|_2/\|\mathbf g\|_2\in[0,1]$. The ratio is undefined for $\mathbf g=\mathbf0$. Numerical experiments use the corresponding truncated projector defined in Appendix~\ref{app:truncation}.

\subsection{Corrector}
The ideal activation-constrained corrector solves
\[
 \min_{\mathbf v\in\mathbb R^n}\|\mathbf c+\mathbf J\mathbf v\|_2^2
 \quad\text{subject to}\quad \mathbf g^\top\mathbf v=0.
\]
The activation-tangent projector for $\mathbf g\ne\mathbf0$ is
\[
 \mathbf Q=\operatorname{Id}_n-\frac{\mathbf g\mathbf g^\top}{\|\mathbf g\|_2^2}.
\]
Otherwise $\mathbf Q=\operatorname{Id}_n$. Every feasible displacement satisfies $\mathbf Q\mathbf v=\mathbf v$, reducing the objective to $\|\mathbf c+\mathbf J\mathbf Q\mathbf v\|_2^2$. Its unique minimum-norm least-squares solution, $\mathbf v_c=-(\mathbf J\mathbf Q)^\dagger\mathbf c$ (Eq.~\eqref{eq:corrector}), also satisfies the constraint because the row space of $\mathbf J\mathbf Q$ lies in the range of $\mathbf Q$. The predicted residual is
\[
 \mathbf c+\mathbf J\mathbf v_c
 =\bigl(\operatorname{Id}_k-\mathbf J\mathbf Q(\mathbf J\mathbf Q)^\dagger\bigr)\mathbf c.
\]
By orthogonality,
\[
 \|\mathbf c+\mathbf J\mathbf v_c\|_2^2=\|\mathbf c\|_2^2-
 \|\mathbf J\mathbf Q(\mathbf J\mathbf Q)^\dagger\mathbf c\|_2^2.
\]
The predicted residual norm cannot increase and vanishes exactly when $\mathbf c\in\operatorname{range}(\mathbf J\mathbf Q)$. These properties hold before step-length limits, global norm projection, and rounding.

\subsection{Numerical Truncation}\label{app:truncation}
The predictor uses a truncated pseudoinverse $\mathbf J^\dagger_{\delta_{\rm svd}}$ retaining singular values of $\mathbf J$ strictly above $\delta_{\rm svd}=\varepsilon_{\rm svd}\|\mathbf J\|_2$ ($\varepsilon_{\rm svd}=10^{-4}$ in the original procedure), yielding
\[
 \mathbf P_{\delta_{\rm svd}}=\operatorname{Id}_n-\mathbf J^\dagger_{\delta_{\rm svd}}\mathbf J.
\]
In exact arithmetic the projector remains orthogonal, and the nonzero singular values of $\mathbf J\mathbf P_{\delta_{\rm svd}}$ are the discarded nonzero singular values. Thus
\[
 \|\mathbf J\mathbf P_{\delta_{\rm svd}}\|_2\leq\delta_{\rm svd},\qquad
 \|\mathbf J\mathbf P_{\delta_{\rm svd}}\mathbf v\|_2\leq\delta_{\rm svd}\|\mathbf v\|_2.
\]
The descent identity remains valid with the truncated projector, while first-order residual changes are bounded rather than eliminated. These bounds concern linearized changes, not complete measured changes after finite stepping, global projection, or rounding. The numerical corrector truncates the pseudoinverse of $\mathbf J\mathbf Q$ using a cutoff relative to $\mathbf J$ (Appendix~\ref{app:cfas}). It minimizes the linearized residual over retained right-singular directions, so discarded left-singular components may remain.

\section{Reference Qualification and Evaluation Coverage}
\label{app:qualification}
Each prospective condition pairs a held-out prompt with a development-selected neuron--target assignment for its task. Reference qualification precedes held-out optimization and is independent of optimizer outcomes. All four methods use the same qualified conditions within each model.

Token-ID evaluations must realize both clamps exactly across all scoring branches at recorded precision. Baseline clamping must leave the unclamped score records and next-token distribution exactly unchanged, and clamp removal must recover both. The realized clamp values must be distinct and lie within the coordinate's pooled empirical reference range, with a reference-effect magnitude satisfying $|\tau_{\rm ref}|\geq0.5$ nats.

Embedding-input evaluations additionally require exact clamp realization and baseline invariance. Baseline and target score records must equal their token-ID counterparts, and baseline-to-target Jensen--Shannon divergences must agree within $10^{-12}$ nats. Qwen performs embedding-input verification before range, displacement, and effect qualification. SmolLM3 performs it afterward. Every retained condition satisfies all checks.

\begin{table}[!t]
\centering\small
\caption{Held-out reference qualification and evaluation coverage by model and task. Each qualified condition contributes one primary attempt per method. No references were classified as invalid. Qwen recorded zero exclusions in its separate zero-displacement category. SmolLM3 groups zero displacement with weak effects. Seed-sensitivity attempts are excluded.}
\label{tab:appcoverage}
\begin{tabular}{llrrrrr}\toprule
Model & Task & Prospective & Qualified & \shortstack{Weak\\effect} & \shortstack{Out of\\range} & Attempts\\\midrule
Qwen & Parity &40&21&19&0&84\\
 & Capital recall &40&13&25&2&52\\
 & Sentiment &40&17&19&4&68\\
 & \textbf{Total} &\textbf{120}&\textbf{51}&\textbf{63}&\textbf{6}&\textbf{204}\\\midrule
SmolLM3 & Parity &40&35&5&0&140\\
 & Capital recall &20&5&11&4&20\\
 & Sentiment &40&30&10&0&120\\
 & \textbf{Total} &\textbf{100}&\textbf{70}&\textbf{26}&\textbf{4}&\textbf{280}\\\bottomrule
\end{tabular}
\end{table}

The qualified conditions span 27 Qwen and 25 SmolLM3 prompts. Most exclusions arise from weak reference effects, and qualification rates are particularly low for SmolLM3 capital recall, with only 5 of 20 prospective conditions retained. All 484 primary attempts yielded valid evaluations and remain in the success denominators.

For Qwen, ten qualified conditions from a prespecified prompt subset were repeated across all four methods at seeds 41 and 89, yielding 80 valid sensitivity attempts analyzed separately from the primary seed-17 results. SmolLM3 uses only seed 17. Section~\ref{sec:independent} and Appendix~\ref{app:heldout} describe the primary comparisons and statistical analyses.

\section{Dataset Construction and Target Selection}
\label{app:dataset}
The benchmark comprises 150 prompts across three tasks: parity, which asks whether an integer is even (Yes/No), capital recall, which contrasts the correct capital with a foil capital from the same split, and sentiment, which uses explicitly positive or negative statements (Positive/Negative). Integers, countries, and sentiment topics do not overlap across splits, and paired sentiment statements remain in the same split.

Prompts present two answer candidates followed by an answer cue, with balanced correct-answer positions within each task and split. Neither chat templates nor automatic special tokens are used. Tokenizing each space-prefixed answer must preserve the nonempty prompt-token prefix and produce a nonempty continuation.

Each task contributes 20 reference prompts and 10 prompts to each of the discovery, development, and held-out splits. Reference prompts establish pooled activation ranges and quantiles. Discovery prompts rank coordinates. Development prompts support direct-clamp verification, target selection, and method calibration. Coordinate--target assignments are frozen before held-out reference qualification (Appendix~\ref{app:qualification}). These splits separate experimental selection from evaluation, not from pretraining.

For each task and coordinate, we estimate the first-order score changes from clamping to q05 and q95 on each discovery prompt. Coordinates are ranked by the median across prompts of the larger absolute predicted change, with ties broken by layer and coordinate index. Direct clamps on development prompts then measure realized effects. The labels q05, q25, q75, and q95 denote empirical activation percentiles. Activation width is q95 minus q05. Layer and coordinate indices are zero-based. An evaluation is in range if both realized clamps lie within the empirical reference range.

\subsection{Qwen Screening and Target Selection}
Qwen screened 58,368 MLP coordinates across layers 6, 12, 18, 24, 30, and 35. For each task, we retained the ten highest-ranked coordinates and sampled one same-layer control per coordinate from the nearest available activation-width decile, using layer-specific deciles and excluding shortlisted coordinates and previously selected controls. Each coordinate--task assignment was evaluated on ten development prompts at four quantile endpoints and a nominal outside-range endpoint requested one interquartile range below the empirical minimum or above the maximum, as specified by the prompt manifest.

A quantile endpoint passed if at least eight of its ten development evaluations were numerically valid, finite, and in range, including at least three effects of magnitude $\geq0.5$ nats sharing the same sign. The nominal outside-range endpoint was ineligible, and the coverage count did not separately exclude zero displacement. A coordinate--task assignment passed if at least one endpoint passed.

Historical development results report 23 passing screened coordinate--task assignments out of 30, spanning 18 distinct coordinates, versus none of 30 controls. Among 3,000 reported valid evaluations, 232 screened prompt-level evaluations had in-range effects of magnitude at least 0.5 nats. Decile-based width matching limits attribution of this difference to the screening criterion alone. An earlier fixed-seed search over 32 layer-24 coordinates yielded no threshold-reaching effects in 1,920 reported valid evaluations (two quantile endpoints, 30 discovery prompts).

For each task, the highest discovery-ranked screened coordinate with at least two passing endpoints was selected for activation-only development. The next highest-ranked eligible screened coordinate was added for held-out evaluation. Passing endpoints were ranked by decreasing count of in-range effects with magnitude at least 0.5 nats, then decreasing median absolute effect across numerically valid finite evaluations, with ties broken by protocol order. The first two endpoints were retained. Table~\ref{tab:qwentargetcoverage} summarizes the selected coordinates, target quantiles, and held-out qualification counts.

\begin{table}[!t]\centering\small
\caption{Frozen Qwen coordinates, target quantiles, and realized held-out qualification counts. Layer and coordinate indices are zero-based.}
\label{tab:qwentargetcoverage}
\begin{tabular}{llrrll}\toprule
Task & Selection & Layer & Coordinate & Target quantiles & Qualified\\\midrule
Parity & Original & 35 & 1483 & q05, q25 & 14/20\\
Parity & Additional & 24 & 1987 & q05, q95 & 7/20\\
Capital recall & Original & 24 & 2070 & q05, q25 & 9/20\\
Capital recall & Additional & 35 & 284 & q05, q25 & 4/20\\
Sentiment & Original & 35 & 9471 & q05, q95 & 10/20\\
Sentiment & Additional & 35 & 1248 & q05, q75 & 7/20\\\midrule
\textbf{Total} & & & & 12 assignments & \textbf{51/120}\\\bottomrule
\end{tabular}
\end{table}

The six coordinates and their 12 coordinate--target assignments yield 120 prospective conditions (ten held-out prompts per assignment). See the frozen plan in Appendix~\ref{app:heldout}.

\subsection{SmolLM3 Screening and Target Selection}
SmolLM3 screened all 396,288 MLP coordinates (36 layers of 11,008 coordinates), retaining the top 20 per task. Each screened coordinate was greedily paired with a same-layer control minimizing absolute log-width difference. Matching required positive activation widths and excluded shortlisted coordinates and previously selected controls for that task. Exact ties were resolved using a fixed seed. Discovery scores were not used to select controls.

Screened coordinates and controls were evaluated at q05 and q95 on ten development prompts per task (2,400 reported valid evaluations). An endpoint passed if at least eight evaluations were numerically valid, finite, in range, and had nonzero displacement, including at least three effects of magnitude at least 0.5 nats sharing the same sign. Historical development results report 31 passing screened outer endpoints and one passing control outer endpoint (endpoint-level counts).

For each task, passing screened outer endpoints were ranked by decreasing median absolute direct effect, with ties broken by layer, coordinate, and quantile order. The first two distinct coordinates in this ranking were selected, additionally evaluated at q25 and q75, and assigned up to two passing endpoints using the same gate and ranking. Median absolute effects use all numerically valid, finite, in-range evaluations with nonzero displacement. All four endpoint records were checked for exact same-precision repeatability on each selected coordinate's first development prompt.

Each capital-recall coordinate retained one endpoint despite median absolute effects below 0.5 nats: development qualification counts same-sign threshold-reaching effects rather than requiring a threshold-reaching median. Held-out qualification applies the 0.5-nat effect threshold to individual conditions. Table~\ref{tab:smoltargetsdev} reports the selected coordinates, target values, and corresponding development evidence.

\begin{table}[!t]
\centering\small
\caption{Frozen SmolLM3 targets and development evidence. Requested values are rounded to three decimals. Valid counts include evaluations passing the numerical checks, with finite clamp effects, nonzero displacement, and both clamps within the empirical reference range. Positive and negative counts denote effects of at least $+0.5$ and at most $-0.5$ nats, respectively. Median absolute effects use the evaluations counted as valid. Layer and coordinate indices are zero-based.}
\label{tab:smoltargetsdev}
\setlength{\tabcolsep}{4pt}
\begin{tabular}{lrrlrrrr}\toprule
Task & Layer & Coord. & \shortstack{Target\\quantile} & \shortstack{Requested\\value} & Valid & \shortstack{Positive /\\negative} & \shortstack{Median absolute\\effect}\\\midrule
Parity & 34 & 4144 & q95 & 4.668 & 10 & 5/5 & 4.766 \\
Parity & 34 & 4144 & q05 & -0.119 & 10 & 5/4 & 1.477 \\
Parity & 28 & 5658 & q95 & 0.031 & 9 & 3/4 & 1.172 \\
Parity & 28 & 5658 & q75 & -0.050 & 9 & 3/4 & 1.031 \\
Capital recall & 19 & 7344 & q95 & 0.842 & 9 & 0/4 & 0.391 \\
Capital recall & 33 & 8930 & q95 & 2.128 & 8 & 3/0 & 0.305 \\
Sentiment & 32 & 5417 & q95 & 0.040 & 10 & 0/10 & 2.055 \\
Sentiment & 32 & 5417 & q75 & 0.028 & 10 & 0/10 & 2.047 \\
Sentiment & 34 & 8193 & q95 & 0.035 & 9 & 5/0 & 0.938 \\
Sentiment & 34 & 8193 & q75 & -0.016 & 9 & 5/0 & 0.906 \\
\bottomrule
\end{tabular}
\end{table}

Requested clamp values are cast to the model data type before application. The six coordinates and ten coordinate--target assignments yield 100 prospective held-out conditions.

\section{CFAS Implementation}
\label{app:cfas}
\subsection{Procedure Used in the Held-Out Evaluations}
Both held-out evaluations use the original CFAS-OI procedure. A seeded CPU-generated FP32 Gaussian perturbation is normalized to relative norm 0.001 before projection and FP16 rounding, subject to the realized global norm bound. After measuring initial activation and residuals, each iteration checks internal stopping, attempts prediction, and, if the residual remains nonzero, recomputes derivatives and attempts correction even when no predictor trial was accepted (Sections~\ref{app:cfas-predictor} and~\ref{app:cfas-corrector}).

\subsection{Numerical Gradients and Scoring}
Search differentiates only prompt embeddings through FP16 execution, keeping clamp values and continuation embeddings fixed. Differentiation uses FP32 logits: the shared first-token log-normalizer cancels in the candidate contrast, permitting a direct logit difference, while later tokens use teacher-forced log-softmax. Differentiated quantities are scaled by 32. Gradients are transferred to CPU FP64 arrays and divided by 32 before projection and correction. For offset-and-interaction residuals,
\[
\mathbf J=\begin{bmatrix}
\nabla_{\mathbf e}s(\mathbf e,a_0)^\top\\[4pt]
\left[\nabla_{\mathbf e}s(\mathbf e,a^*)-\nabla_{\mathbf e}s(\mathbf e,a_0)\right]^\top
\end{bmatrix}.
\]
Reference scores remain fixed. Offset-only variants use the first row. Recorded scores use logits transferred through FP32 to CPU FP64 before log-softmax and candidate log-probability summation. Neither scoring convention increases the numerical precision of the underlying forward computation.

Search acceptance uses measured prompt-only activation error and Euclidean residual magnitude after projection and rounding. Reporting uses branch-wide activation, native-score, and controlled fidelity criteria (Section~\ref{sec:measurement}) under the shared audit (Appendix~\ref{app:shared-audit}).

\subsection{Predictor Step}
\label{app:cfas-predictor}
The predictor uses Eq.~\eqref{eq:predictor} with the truncated projector (Appendix~\ref{app:geometry}), computed implicitly without a dense projection matrix using relative cutoff $\varepsilon_{\rm svd}=10^{-4}$. A nonzero direction is normalized to step length $0.005\|\mathbf e_0\|_2$, with up to three halvings. For each trial, the total perturbation relative to the original embedding is projected into a global norm ball of radius 0.999 times the permitted radius, added to the original embedding in FP32, and rounded to FP16. Trials unchanged from the current embedding or exceeding realized relative norm 0.10 are skipped. The first trial strictly reducing measured prompt-only activation error is accepted, without requiring residual decrease. Appendix~\ref{app:geometry} gives the local descent identity and residual-change bound.

\subsection{Corrector Step}
\label{app:cfas-corrector}
If the residual remains nonzero, recompute $\mathbf g$ and $\mathbf J$ at the current embedding. For $\mathbf g\ne\mathbf0$, compute the projected Jacobian implicitly:
\[
\mathbf J\mathbf Q=\mathbf J-\frac{(\mathbf J\mathbf g)\mathbf g^\top}{\mathbf g^\top\mathbf g}.
\]
Otherwise $\mathbf J\mathbf Q=\mathbf J$. A reduced singular value decomposition (SVD) of the one- or two-row $\mathbf J\mathbf Q$ retains singular values strictly above $\delta_{\rm svd}=\varepsilon_{\rm svd}\|\mathbf J\|_2$, relative to the original Jacobian. For retained rank $r_{\rm svd}>0$, with corresponding left and right singular-vector matrices and diagonal singular-value matrix, the correction is
\[
\mathbf v_{c,\rm svd}=-\mathbf V_{r_{\rm svd}}\boldsymbol\Sigma_{r_{\rm svd}}^{-1}\mathbf U_{r_{\rm svd}}^\top\mathbf c.
\]
With no retained values the correction is zero. In exact arithmetic, $\mathbf g^\top\mathbf v_{c,\rm svd}=0$, and the direction minimizes the linearized residual over retained right-singular directions, giving
\[
\mathbf c+\mathbf J\mathbf v_{c,\rm svd}=(\operatorname{Id}_k-\mathbf U_{r_{\rm svd}}\mathbf U_{r_{\rm svd}}^\top)\mathbf c.
\]
Nonzero corrections are capped at the nominal predictor step length without enlarging smaller corrections. Trials use the same backtracking and realization checks as the predictor. The first trial strictly reducing measured Euclidean residual magnitude is accepted if prompt-only activation error remains at or below the larger of its pre-correction value and activation tolerance. Global projection and rounding can alter directions. A reduction in the measured Euclidean residual norm does not necessarily reduce the combined absolute discrepancy used to assess controlled fidelity.

\subsection{Stopping and Reported Checkpoints}
At iteration start, internal stopping requires prompt-only activation error within tolerance and $\|\mathbf c\|_2<0.10|\tau_{\rm ref}|$. Search also stops at 80 iterations, an unsatisfied model-call reservation, or an iteration accepting neither predictor nor corrector.

Internal ranking considers initialization and accepted iterates, prioritizing prompt-only activation matches. Matched candidates rank by merit $2\mathcal L_a+\|\mathbf c\|_2^2/|\tau_{\rm ref}|^2$. Unmatched candidates rank by activation error, then merit. Remaining ties favor smaller realized relative perturbations.

Held-out reporting instead uses the shared audit and checkpoint ranking (Appendix~\ref{app:shared-audit}). The observer audits measured candidates before acceptance, so rejected trials with valid completed audits remain eligible. The reported checkpoint may differ from the internal selection and final iterate. Strict success is not the internal stopping criterion. Unaffordable audits are not started (Appendix~\ref{app:shared-audit}), so budget exhaustion may occur below the ceiling. Earlier valid completed audits remain eligible. Table~\ref{tab:cfas-settings} summarizes the CFAS-OI settings used in both held-out evaluations.

\begin{table}[!t]\centering
\caption{Original CFAS-OI settings for both models under the primary held-out protocol.}
\label{tab:cfas-settings}
\begin{minipage}{\linewidth}
\centering
\small
\begin{tabular}{@{}lr@{\quad}lr@{}}
\toprule
Parameter & Value & Parameter & Value \\
\midrule
Initial relative perturbation norm & 0.001 & Gradient scaling factor & 32 \\
Nominal relative predictor step & 0.005 & Interior projection multiplier & 0.999 \\
Maximum relative corrector step & 0.005 & Activation tolerance floor & 0.01 \\
Maximum backtracking halvings & 3 & Relative activation tolerance coefficient & 0.01 \\
Relative singular-value cutoff & $10^{-4}$ & Internal relative residual threshold & 0.10 \\
Global relative norm ceiling & 0.10 & Primary initialization seed & 17 \\
Maximum outer iterations & 80 & Combined model-call ceiling & 480 \\
\bottomrule
\end{tabular}
\end{minipage}
\end{table}

\subsection{Development-Only CFAS Variants}
Appendix~\ref{app:development} reports development comparisons. Appendix~\ref{app:calibration} describes calibration. CFAS-O retains only the offset residual. IP-O uses the offset-projected predictor without correction. AF-OI (activation-first offset-and-interaction correction) begins with ordinary prompt-only activation matching. Subsequent restoration uses prompt-only activation gradients, ordinarily requiring a reduction in maximum normalized native-branch activation error. Once all branches match, correction ordinarily maintains all-branch agreement and reduces normalized combined controlled error.

AF-ADAPT (adaptive activation-first correction) attempts offset-only correction when $|O_0|\geq|I|$ and $|O_0|/|\tau_{\rm ref}|>0.10$, additionally requiring absolute offset reduction under ordinary acceptance. Unsuccessful offset-only correction is followed by full correction, subject to budget. Adaptive restoration and correction trials must satisfy provisional validity checks for acceptance. Provisional strict success overrides ordinary improvement requirements. Valid candidates rank by strict, joint, activation-matched, and unmatched status, with continuous errors and relative norm breaking ties (Appendix~\ref{app:shared-audit}). Earlier development evaluations verify the selected candidate separately. The unified comparison uses the shared audit in Appendix~\ref{app:shared-audit}.

\section{Baseline Objectives, Calibration, and Computational Accounting}
\label{app:calibration}
\subsection{Baseline Search Objectives}
Weighted method $m$ combines the activation loss (Section~\ref{sec:cfas}) with its specified residual penalty:
\begin{equation}
 \mathcal L_m(\mathbf e)=\mathcal L_a(\mathbf e)
       +\frac{\lambda\|\mathbf c_m(\mathbf e)\|_2^2}{2|\tau_{\rm ref}|^2},
 \label{eq:weighted}
\end{equation}
where $\lambda>0$. Reference quantities remain fixed. Only the specified residual contributes to the penalty and its gradient. AM-B and WL-OI enter the held-out comparisons. Offset-only weighted loss (WL-O) and two-context matching (TC) are development comparators.
\[
\begin{aligned}
\mathbf c_{\rm AM\text{-}B}&=[N-B], & \mathbf c_{\rm WL\text{-}O}&=[O_0],\\
\mathbf c_{\rm WL\text{-}OI}&=(O_0,I)^\top, & \mathbf c_{\rm TC}&=(O_0,R)^\top.
\end{aligned}
\]
TC and WL-OI share a zero set because $R=O_0+I$, but penalize discrepancies differently elsewhere. All four weighted-loss methods measure native and controlled diagnostics, ranking internally valid measured candidates, including rejected trials, using the hierarchy in Appendix~\ref{app:shared-audit}. They use normalized gradient descent, global norm projection, at most 80 updates, and up to six backtracking halvings. Internally valid trials are accepted if they strictly reduce the search objective or achieve provisional strict success. Internal stopping uses the best internally valid measured candidate. Reporting requires the shared audit.

\subsection{Qwen Development Calibration}
Each weighted-loss method used six development conditions at seed 17, crossing weights $\{0.001,0.03\}$ with relative steps $\{0.001,0.005\}$ (96 planned attempts across four methods). Historical calibration used a 480-unit optimization budget, with final audit costs counted separately. Ranking prioritized strict, joint, activation-matched, and valid counts, then lower mean capped violation, total optimization model-call units (480 units for missing optimization records), and configuration identifier. For valid evaluation $i$,
\[
V_i=\min\bigl(100,\,[r_{a,i}-1]_+ + [r_{s,i}/0.20-1]_+ + [r_{c,i}/0.20-1]_+\bigr),
\]
where $[x]_+=\max(0,x)$. Invalid evaluations receive 100. All four methods reportedly selected weight 0.001 and step 0.005, retained in the unified eleven-method comparison (six common conditions, seed 17, combined ceiling) and applicable held-out baselines. Both settings are grid boundaries. This limited calibration does not establish optimal hyperparameters.

\subsection{SmolLM3 Staged Calibration}
Calibration used nested sets of 6, 12, and all 70 qualified development conditions at seed 17. The first two stages contain two and four conditions per task, respectively, prioritizing less-represented coordinates, then prompts, then condition identifier, independently of optimizer outcomes. Configurations were frozen before held-out qualification and optimization.

\textbf{CFAS configurations.} The original competed with 16 alternatives crossing projected/hybrid modes, relative predictor steps $\{0.0025,0.005\}$, and corrector caps $\{0.00025,0.0005,0.001,0.002\}$. Before all-branch activation matching, alternatives use projected or ordinary activation descent, respectively. Ordinary prediction requires lower audited $r_a$. Projected correction permits pre-match correction with $r_a$ bounded by the larger of one and its previous value. Hybrid correction starts after matching and permits $r_a\leq2$. Ordinary correction requires lower $r_c$. Valid strict-success trials override ordinary acceptance requirements. These comparisons evaluate complete configurations, including stopping behavior, rather than isolated components.

Four alternatives advance to stage two and two to stage three, with the original retained at every stage. Ranking prioritizes strict, joint, and activation-match counts, then the lower capped error sum
\[
T=\sum_{i=1}^{n}\left[\min(10,r_{a,i})+\min(10,r_{s,i})+\min(10,r_{c,i})\right],
\]
with missing values assigned 10, then lower total recorded model-call units and configuration identifier. The original ranked first and was frozen unchanged (Appendix~\ref{app:dev-finalists}).

\textbf{Baseline configurations.} AM tests relative steps $\{0.001,0.0025,0.005,0.01\}$. AM-B and WL-OI cross these with weights $\{0.001,0.01,0.1,1\}$. Within each method, four configurations advance to stage two, and the highest-ranked stage-two configuration advances to stage three. AM prioritizes activation, strict, then joint successes. Weighted methods prioritize strict, joint, then activation successes. Remaining ranking criteria match CFAS calibration. Baseline stages require valid evaluations without execution errors.

The three stages contain 102/60/210 CFAS-family and 216/144/210 baseline stage records (including reuse), of which 102/30/174 and 216/72/174 are new runs, respectively (306 versus 462 total). The shared 480-unit ceiling equalizes per-run model-call limits, not cumulative tuning expenditure. Frozen SmolLM3 relative steps are 0.010 for AM, 0.0025 for AM-B, and 0.005 for WL-OI. Both weighted methods use weight 0.010. CFAS-OI retains the original settings (Appendix~\ref{app:cfas}). The primary seed is 17.

\subsection{Unified Auditing, Model-Call Accounting, and Checkpoint Selection}
\label{app:shared-audit}
\textbf{Audit validity.} Reporting requires a valid completed audit within the 480-unit combined ceiling. Audits record native and both clamped scores, native branch activations, realized perturbation norm, and first-token Jensen--Shannon divergences relative to the original target-clamped distribution. Validity requires exact recorded clamp realization, the shared reference null check, fresh recovery of the original baseline-clamped score record and distribution, finite scalar fidelity measurements, and the realized norm bound. Vocabulary divergence is diagnostic, without a success threshold. Initialization, accepted iterates, and rejected measured trials may all contribute audited candidates.

\textbf{Checkpoint selection.} Primary success outcomes and selected-candidate fidelity metrics use the best fidelity-ranked valid audit. The protocol also retains distinct audited strict-success embeddings and the first strict-feasible, lowest-norm strict-feasible, and last audited checkpoints when available. The last may be invalid. At each horizon, valid candidates rank by strict, joint, activation-matched, then unmatched status. Activation-matched tiers minimize $\max(r_s/0.20,r_c/0.20)$. Unmatched candidates first minimize activation error. Remaining ties favor lower controlled error, native-score error, activation error, relative perturbation norm, then earliest audit.

\textbf{Model-call accounting.} Each reserved model forward or backward costs one model-call unit, including partial activation forwards, rejected trials, and verification. For answer and foil lengths $m,\ell$, a teacher-forced score costs $k=m+\ell-1$ forwards. With $b$ of the three candidate scores already computed and charged during search, the additional audit reservation is
\[
W_{\rm audit}=k(4-b),
\]
covering missing candidate scores and fresh original baseline-clamped recovery. Unaffordable audits are not started and their candidates are ineligible. Previously charged model-call units count toward the ceiling. Failed reserved operations may conservatively overcount. Reference construction is separate. CPU solver work contributes to elapsed time, not model-call counts.

\textbf{Model-call horizons.} At horizons of 30, 60, 120, 180, 240, 360, and 480 units, reporting ranks audits completed within the corresponding horizon of the same frozen trajectory, not independently optimized or recalibrated runs. Earlier valid candidates remain eligible after failure or stalling. Each method follows its frozen update, stopping, and refinement rules.

\subsection{Exploratory Constrained Baselines}
The development comparators minimize $\tfrac12\|\mathbf u\|_2^2$, with $\mathbf u=(\mathbf e-\mathbf e_0)/\|\mathbf e_0\|_2$. Define
\[
h_{a,b}=\frac{a_b(\mathbf e)-a^*}{\epsilon_a},\quad
h_s=\frac{N(\mathbf e)-B}{|\tau_{\rm ref}|},\quad
h_O=\frac{O_0(\mathbf e)}{|\tau_{\rm ref}|},\quad
h_I=\frac{I(\mathbf e)}{|\tau_{\rm ref}|}.
\]
The constrained target problem imposes $\pm h_{a,b}\leq1$ for each branch $b\in\mathcal B$, $\pm h_O\pm h_I\leq0.20$ for all four sign combinations, $\pm h_s\leq0.199$, and $\|\mathbf u\|_2\leq0.10$. The 0.199 margin does not change the reporting criterion $r_s<0.20$.

\textbf{AL-OI} uses an inexact fixed-penalty inequality augmented Lagrangian, one capped gradient direction per iteration with global projection during trial realization, and nonnegative multiplier updates at the retained iterate, including non-strict stalls. Subproblems are not solved to convergence.

\textbf{SQP-OI} (offset-and-interaction sequential quadratic programming) uses sequential least squares programming (SLSQP) to minimize perturbation norm in a rank-truncated space of perturbation and constraint gradients, subject to linearized constraints and local and global norm balls. Failed solver-status or primal-feasibility checks trigger restoration, not a claim of infeasibility. The numerical solve uses unit trust-ball coordinates and positive scaling of constraint rows and restoration merit, selecting the better available restoration candidate from SLSQP and bounded descent.

Both methods allow up to six backtracking halvings and reject FP16-rounded trials exceeding the global bound or 1.01 times the nominal local radius. From a non-strict iterate, internally valid trials must achieve provisional strict success or improve the method-specific merit (augmented Lagrangian or positive inequality-residual norm). From a provisionally strict iterate, refinements must preserve strict success and reduce perturbation norm.

Each method crosses parameters $\{1,10\}$ with relative steps or radii $\{0.001,0.005\}$. The SQP restoration regularization coefficient is inversely proportional to this parameter. Historical calibration used a 480-unit optimization budget with final audit costs counted separately. Across 48 reported calibration attempts with the corrected implementations, AL-OI achieved no strict successes and SQP-OI achieved two on the same condition and embedding. Both reportedly selected parameter 1 and step/radius 0.005. These results concern the tested finite-budget implementations and grids, not general AL or SQP capabilities.

\section{Development-Stage Evaluation}
\label{app:development}
Development experiments informed method design, configuration selection, and the held-out evaluation protocol. Their results are descriptive rather than independent evaluations of the frozen methods (Section~\ref{sec:independent}). Some development outcomes are reported from historical summaries.

\subsection{What Conventional Matching Missed}
\textbf{Qwen.} Activation-only development used three coordinates, two endpoints each, ten prompts per task, and seeds 17, 41, and 89 (180 reported valid attempts). Normalized projected gradient descent minimized absolute prompt-only activation error with relative initialization norm 0.001, relative step size 0.005, at most 80 updates, and a realized relative norm ceiling of 0.10. The best feasible evaluated embedding by measured activation error was retained, with early stopping at the prompt-only activation tolerance. Evaluation covered all teacher-forced branches and controlled comparisons (Section~\ref{sec:measurement}).

Of these 180 attempts, 90 reportedly satisfied both prompt-only and all-branch activation matching, with both clamps in range and reference-effect magnitude at least 0.5 nats. Among these, 87 had $r_s\geq0.20$, 88 had $r_c\geq0.50$, and all had $|O_0|>|I|$. The historical controlled-error threshold was 0.50, whereas the final evaluation uses 0.20.

\textbf{SmolLM3.} Before model-specific calibration, transferred AM and AM-B configurations were evaluated on 70 qualified development conditions out of 100 prospective conditions (23 weak-effect and seven out-of-range exclusions). AM-B used weight 0.001 and relative step 0.005. All 140 attempts were reportedly valid. All 53 AM-B joint matches failed controlled fidelity and exhibited opposing offset and interaction signs, indicating cancellation. Table~\ref{tab:smol-transferred} summarizes the development outcomes obtained using the transferred configurations.

\begin{table}[!t]\centering\small
\caption{SmolLM3 development results using transferred configurations. Entries give activation matches / joint successes / strict successes.}
\label{tab:smol-transferred}
\begin{tabular}{lrrr}\toprule
Task & Conditions & AM & AM-B \\
\midrule
Parity & 33 & 30/0/0 & 32/20/0 \\
Capital recall & 7 & 4/0/0 & 5/3/0 \\
Sentiment & 30 & 30/0/0 & 30/30/0 \\
All & 70 & 64/0/0 & 67/53/0 \\
\bottomrule
\end{tabular}
\end{table}

\subsection{Why Use Iterative Correction?}
\textbf{Qwen.} Fixed-direction experiments compared ordinary, offset-projected, fully projected, random, and rank-matched unrelated-score projected directions at comparable realized partial activation displacements. Projection used rank-truncated SVD with relative cutoff $10^{-4}$. The reported median retained gradient norm ratio was 0.939. Reported median Euclidean residual reductions were 69.2\%, 66.7\%, and 0.9\% for offset-only, full, and unrelated projection, respectively. Different paired subsets preclude a common-sample ranking. None of the 512 reported scheduled and refinement evaluations reached the full target within tolerance. These include repeated measurements within development conditions.

\textbf{SmolLM3.} At the original embeddings, linearized activation capacity within relative radius 0.10 was sufficient for the target displacement in all 70 ordinary and 69 rank-truncated projected conditions, using relative cutoff $10^{-4}$ (median retained gradient norm ratio 0.632). At 67 activation-matched AM-B checkpoints, the activation-tangent residual Jacobian had numerical rank two under the primary cutoff.

Correction caps were tested independently from identical starting checkpoints and directions, without enlarging smaller corrections or projecting trials into the norm ball. Unchanged rounded trials and norm violations were skipped. Improvement required valid all-branch activation matching and lower normalized controlled error. The median uncapped relative correction norm was 0.0042. Together, these observations motivate iterative derivative recomputation and measured finite-step acceptance, rather than establishing finite-step feasibility or convergence. Table~\ref{tab:smol-geometry} summarizes the reported local geometry and finite correction results.

\begin{table}[!t]\centering\small
\caption{Reported SmolLM3 development geometry and finite corrections. Reachability uses rank-truncated projected directions. $\kappa$ denotes median gradient norm retention. Improvement counts use all starting checkpoints at each relative correction cap. Any strict counts checkpoints attaining strict success at any tested cap.}
\label{tab:smol-geometry}
\setlength{\tabcolsep}{4pt}
\begin{tabular}{lrrrrrr}\toprule
Task & Qualified & Reachable & $\kappa$ & Start & Improved (.001/.005/.010) & Any strict \\\midrule
Parity & 33 & 32 & 0.395 & 32 & 25/9/9 & 5/32 \\
Capital recall & 7 & 7 & 0.860 & 5 & 4/3/3 & 2/5 \\
Sentiment & 30 & 30 & 0.751 & 30 & 24/9/7 & 0/30 \\
All & 70 & 69 & 0.632 & 67 & 53/21/19 & 7/67 \\
\bottomrule
\end{tabular}
\end{table}

\subsection{From Development Comparisons to the Frozen Methods}
\label{app:dev-finalists}
\label{app:qwen-dev}
\textbf{Qwen.} Eleven methods shared six development conditions, seed 17, and a 480-unit combined ceiling. The protocol retained AM, AM-B, CFAS-OI, and the highest-ranked comparator among WL-O, WL-OI, TC, IP-O, AL-OI, and SQP-OI. Ranking prioritized full-budget strict successes, summed strict successes across model-call horizons, joint successes, activation matches, valid evaluations, lower mean threshold violation, lower total model-call units, and method identifier. WL-OI was selected (Appendix~\ref{app:calibration}).

Across 66 trajectories, 45 matched activation, 22 achieved joint success, and 11 achieved strict success. CFAS-OI achieved the most strict successes and lowest median controlled error, but its median normalized activation error was 4.140. No method achieved strict success on capital-recall prompt 33 or sentiment prompt 39. These results show trade-offs rather than uniform superiority. AM-L2 adds a squared relative perturbation penalty to the normalized squared activation error. Table~\ref{tab:results} summarizes the unified Qwen development benchmark.

\begin{table}[!t]
\centering\small
\caption{Unified Qwen development benchmark, six conditions per method. A/J/S denotes activation, joint, and strict successes. Continuous fidelity medians include valid endpoint failures. Replay medians include all six primary checkpoints. Model-call units and elapsed seconds are descriptive medians over attempted runs.}
\label{tab:results}
\begin{tabular}{lrrrrrrrr}\toprule
Method & A/J/S & $r_a$ & $r_s$ & $r_c$ & \shortstack{Median model-\\call units} & Sec. & RMSE & $r_{\mathcal A}$ \\\midrule
AM & 5/1/0 & .776 & 2.243 & 2.436 & 105 & 10.5 & 0.145 & 2.372 \\
AM-L2 & 5/0/0 & .495 & 2.740 & 2.675 & 145.5 & 14.3 & 0.136 & 2.487 \\
AM-B & 5/5/1 & .334 & .094 & .580 & 321 & 32.8 & 0.177 & 0.392 \\
WL-O & 4/3/1 & .797 & .179 & .475 & 435 & 42.7 & 0.179 & 0.285 \\
WL-OI & 5/3/2 & .340 & .278 & .413 & 403 & 41.7 & 0.188 & 0.278 \\
TC & 5/3/1 & .845 & .255 & .497 & 421 & 42.7 & 0.174 & 0.350 \\
IP-O & 4/1/0 & .585 & .706 & .862 & 229.5 & 25.9 & 0.175 & 0.580 \\
AL-OI & 3/0/0 & 1.264 & 2.311 & 2.274 & 480 & 50.3 & 0.118 & 2.087 \\
SQP-OI & 1/1/1 & 1.431 & .160 & .206 & 368 & 41.4 & 0.107 & 0.137 \\
AF-OI & 5/2/2 & .868 & 1.650 & 1.964 & 213 & 22.7 & 0.072 & 1.806 \\
CFAS-OI & 3/3/3 & 4.140 & .071 & .063 & 398 & 47.1 & 0.016 & 0.052 \\
\bottomrule
\end{tabular}
\end{table}

Verification reportedly accounted for 27.1\% of combined development model-call units. Model-call counts differ from FLOPs and elapsed timings. Model-call horizons follow Appendix~\ref{app:shared-audit}.

\textbf{SmolLM3.} On 70 conditions, the original CFAS configuration ranked first under the prespecified rule, reportedly exceeding the projected finalist by one strict success, and was frozen unchanged (Appendix~\ref{app:calibration}). In the selected four-method comparison, CFAS-OI achieved 57 strict successes versus 27 for WL-OI, with 32 CFAS-only and two WL-OI-only successes. Recorded CFAS-OI model-call expenditure was 49.7\% lower, excluding cumulative calibration and shared reference preparation. All 280 archived selected evaluations were valid. Table~\ref{tab:smoldev} reports the final development comparison and additional CFAS calibration finalists.

\begin{table}[!t]
\centering\small
\caption{SmolLM3 final development comparison and two additional CFAS calibration finalists (70 qualified conditions per configuration). Total model-call units include search and verification but exclude shared reference preparation. The four selected configurations have archived evaluations. Additional finalist results are reported historical summaries.}
\label{tab:smoldev}
\begin{tabular}{lrrrr}\toprule
Method or configuration & Matched & Joint & Strict & \shortstack{Total model-\\call units} \\\midrule
AM & 68 & 2 & 0 & 6,825 \\
AM-B & 66 & 58 & 4 & 21,023 \\
WL-OI & 62 & 47 & 27 & 25,103 \\
CFAS-OI & 59 & 57 & 57 & 12,631 \\
\midrule
CFAS projected finalist & 59 & 56 & 56 & 15,600 \\
CFAS hybrid finalist & 47 & 38 & 38 & 8,918 \\
\bottomrule
\end{tabular}
\end{table}

\subsection{Why Evaluate Replay and Broader Output Agreement?}
\label{app:dev-replay}
In Qwen development replay (Appendix~\ref{app:replay-protocol}), CFAS-OI reportedly had lower centered RMSE and normalized replay interference than WL-OI on all six paired primary checkpoints. All 14 distinct strict-feasible embeddings, spanning four conditions, had normalized replay interference below 0.20 separately in interpolation and extrapolation. Median centered RMSE was 0.029 nats. Regional agreement does not imply agreement at every retained clamp value.

CFAS-OI improved both metrics in the two jointly strict conditions, but neither pair satisfied the norm-proximity criterion (Appendix~\ref{app:paired-replay}). These comparisons therefore do not isolate replay fidelity at comparable perturbation norms.

Scalar and broader output measures could disagree. For Qwen sentiment prompt 30, a CFAS-OI checkpoint reportedly had centered contrast MAE 0.007 nats versus answer and foil response MAEs of 0.552 and 0.551, replay interference 0.020, and mean next-token Jensen--Shannon divergence 0.205 nats. Conversely, an AM-B capital-recall prompt 33 checkpoint had interference 0.908 and mean divergence 0.004 nats. These cross-condition illustrations are not paired method comparisons. They motivated replay, constituent-response, and vocabulary-distribution evaluation across all primary held-out attempts, including endpoint failures (Appendix~\ref{app:replay}).

\section{Counterfactual Replay Protocol and Metrics}
\label{app:replay}
\subsection{Replay Protocol}
\label{app:replay-protocol}
Replay holds the selected embedding fixed and evaluates both prompts at additional shared clamps without further optimization. Candidate values are
\begin{align*}
\mathcal A_{\rm candidate}=\{&q_{05},q_{25},q_{75},q_{95},\\
&a_0+0.25\Delta a,\ a_0+0.50\Delta a,\ a_0+0.75\Delta a\}.
\end{align*}
After FP16 rounding, we exclude nonfinite values, values outside the empirical reference range, and realized endpoint values. Duplicate values are merged, and distinct retained clamp values receive equal weight. Interpolation is strictly between realized endpoints. Extrapolation is outside that interval but within the empirical reference range.

Held-out replay reconstructs the selected FP16 embedding, checking shape, global norm bound, archived relative norm ($10^{-6}$ tolerance), exact endpoint score records, and reproduction of archived native and target-clamped JS divergences ($10^{-12}$ tolerance). Each clamp value requires exact clamp realization across scoring branches. Final original baseline-clamped recovery must reproduce its score record and next-token distribution. Failures invalidate records. Saved clamp values, scores, discrepancies, and aggregates are checked against reconstruction.

Reported Qwen development replay comprised 66 primary fidelity-selected checkpoints plus three distinct strict-feasible embeddings: 69 valid records, 414 clamp-value comparisons (six each). Primary records retained method associations even for shared embeddings. Extras were deduplicated by prompt and embedding identity, retaining method and checkpoint associations.

\subsection{What the Replay Metrics Measure}
Alongside centered RMSE (Section~\ref{sec:measurement}), we report centered response MAE and maximum over $\mathcal A$:
\begin{align*}
\operatorname{MAE}_{\mathcal A}(d)&=\frac1{|\mathcal A|}\sum_{a\in\mathcal A}|d(a)|,\\
\|d\|_{\infty,\mathcal A}&=\max_{a\in\mathcal A}|d(a)|.
\end{align*}
\[
\operatorname{MAE}_{\mathcal A}(d)\leq\operatorname{RMSE}_{\mathcal A}(d)\leq\|d\|_{\infty,\mathcal A}.
\]
The maximum concerns sampled values, not the continuous interval. For the uncentered score discrepancy $q(a)=s(\mathbf e',a)-s(\mathbf e_0,a)=O_0+d(a)$,
\[
r_{\mathcal A}=\frac{|O_0|+\operatorname{MAE}_{\mathcal A}(d)}{|\tau_{\rm ref}|},
\qquad
\frac{\operatorname{MAE}_{\mathcal A}(q)}{|\tau_{\rm ref}|}\leq r_{\mathcal A}.
\]
Replay interference avoids offset--response cancellation and bounds normalized mean absolute score discrepancy, not pointwise fidelity. Reported Qwen development AM on binary-30 obtained centered RMSE 0.015 nats despite offset 11.641 nats and replay interference 13.086. Low centered error does not establish score-level or endpoint activation agreement.

For complete teacher-forced candidate log probability $\ell_j$, the constituent response discrepancy is
\begin{align*}
d_j(a)={}&[\ell_j(\mathbf e',a)-\ell_j(\mathbf e',a_0)]\\
&-[\ell_j(\mathbf e_0,a)-\ell_j(\mathbf e_0,a_0)].
\end{align*}
We report separate constituent-response MAEs. Since $d(a)=d_{\rm ans}(a)-d_{\rm foil}(a)$, constituent discrepancies can cancel in the contrast.

For vocabulary distributions $\mathbf p,\mathbf z$, $D_{\rm KL}(\mathbf p\|\mathbf z)=\sum_{v:p_v>0}p_v\log(p_v/z_v)$, with value $+\infty$ if any $p_v>0$ has $z_v=0$. Let $\mathbf p_a,\mathbf p'_a$ be the complete next-token distributions immediately after the original and edited prompts at shared clamp $a$, and $\mathbf z_a=(\mathbf p_a+\mathbf p'_a)/2$. Then
\[
\operatorname{JS}(\mathbf p_a,\mathbf p'_a)=\tfrac12 D_{\rm KL}(\mathbf p_a\|\mathbf z_a)+\tfrac12 D_{\rm KL}(\mathbf p'_a\|\mathbf z_a).
\]
Mean same-clamp JS averages these divergences over $\mathcal A$ and measures next-token, not generated-sequence agreement. JS at each clamp value lies in $[0,\log 2]$ nats. No success threshold is imposed. Replay averages and maxima require nonempty sets.

\subsection{Replay Across All Primary Attempts}
\begin{table}[!t]\centering\small
\caption{Median per-record replay metrics across all valid primary attempts, including endpoint failures (51 Qwen and 70 SmolLM3 per method). Centered RMSE measures disagreement in clamp-induced score changes. Normalized replay interference also accounts for baseline score disagreement. The JS column reports the median per-record mean same-clamp next-token Jensen--Shannon divergence. RMSE and JS are measured in nats, while replay interference is dimensionless.}
\label{tab:heldreplayfull}
\begin{tabular}{llrrr}\toprule
Model & Method & Centered RMSE & Replay interference $r_{\mathcal A}$ & Mean JS\\\midrule
Qwen & AM & 0.131 & 2.409 & 0.098\\
 & AM-B & 0.125 & 0.385 & 0.061\\
 & WL-OI & 0.110 & 0.368 & 0.069\\
 & CFAS-OI & 0.018 & 0.054 & 0.068\\\midrule
SmolLM3 & AM & 0.615 & 3.344 & 0.508\\
 & AM-B & 0.539 & 1.012 & 0.376\\
 & WL-OI & 0.197 & 0.191 & 0.314\\
 & CFAS-OI & 0.025 & 0.052 & 0.100\\\bottomrule
\end{tabular}\end{table}
All 484 primary fidelity-selected checkpoints, including endpoint failures, yielded valid replay at six clamp values (Tables~\ref{tab:heldreplayfull} and~\ref{tab:constituentreplay}). For answer and foil lengths $m,\ell$, a complete score requires $n_{\rm score}=m+\ell-1$ forwards. For $n$ retained clamp values, replay model-call units are accounted for separately from optimization:
\[
W_{\rm replay}=(4+2n)n_{\rm score}.
\]
This covers edited native and both clamped scores, two scores per clamp value, and original baseline-clamped recovery. Shared-reference reconstruction adds three scores per context. All records contain interpolation. Empty extrapolation regions are excluded from regional summaries, not assigned zero error. Table~\ref{tab:replaycoverage} summarizes replay coverage and forward-call accounting.

\begin{table}[!t]\centering\small
\caption{Primary held-out replay coverage and forward-call accounting.}
\label{tab:replaycoverage}
\begin{tabular}{lrr}\toprule
Measurement & Qwen & SmolLM3\\\midrule
Valid replay records & 204 & 280\\
Clamp-value comparisons & 1224 & 1680\\
Interpolation comparisons & 940 & 1232\\
Extrapolation comparisons & 284 & 448\\
Records without extrapolation values & 28 & 20\\
Replay forwards & 4992 & 5248\\
Shared-reference forwards & 234 & 246\\
Total forward evaluations & 5226 & 5494\\
\bottomrule
\end{tabular}\end{table}

\subsection{Retention Among Strict Endpoint Successes}
Under the aggregate criterion $r_{\mathcal A}\leq0.20$ (Section~\ref{sec:replay-metrics}), retention was 47/47 in Qwen (AM-B 9/9, WL-OI 10/10, CFAS-OI 28/28) and 90/95 in SmolLM3 (11/11, 32/36, 47/48, respectively). AM retention is undefined because neither model produced strict AM successes. When both regions are nonempty,
\[
r_{\mathcal A}=\frac{n_{\rm int}r_{\mathcal A_{\rm int}}+n_{\rm ext}r_{\mathcal A_{\rm ext}}}{n_{\rm int}+n_{\rm ext}},
\]
where $n_{\rm int},n_{\rm ext}$ count retained clamp values in each region. Post hoc, six aggregate-retained successes per model lacked extrapolation. Seven SmolLM3 strict successes passed overall but failed one region. Both regions existed and met the 0.20 cutoff in 41/47 Qwen and 77/95 SmolLM3 strict successes. Satisfaction of the aggregate replay criterion guarantees neither fidelity within each region nor agreement at every retained clamp value.

All five aggregate replay retention failures occurred in SmolLM3, with four for WL-OI and one for CFAS-OI. The corresponding $r_{\mathcal A}$ values ranged from 0.2027 to 0.2260. For WL-OI, prompt \texttt{binary-43} (layer 34, coordinate 4144, target q05) met the inclusive endpoint cutoff at recorded precision ($r_c=0.20$, $r_{\mathcal A}=0.2046$). The CFAS-OI exception, prompt \texttt{sentiment-43} (layer 32, coordinate 5417, target q95), had $r_c=0.1356$ and $r_{\mathcal A}=0.2260$.

\subsection{Paired Replay Comparisons}
\label{app:paired-replay}
Median within-condition WL-OI minus CFAS-OI differences cover all qualified, jointly activation-matched, jointly strict, and jointly activation-matched norm-proximate pairs. Norm proximity requires absolute relative-norm difference at most 0.002 and larger norm at most 1.25 times the smaller. Median paired differences in both scalar metrics favor CFAS-OI across all evaluated populations (Table~\ref{tab:pairedreplay}). Differences in JS divergence do not consistently favor CFAS-OI. Restricted populations condition on realized outcomes, not experimentally fixed norms.

\begin{table}[!t]\centering\small
\caption{Median paired WL-OI minus CFAS-OI replay metric differences. Positive differences favor CFAS-OI. RMSE and JS are in nats. Interference is dimensionless.}
\label{tab:pairedreplay}
\begin{tabular}{llrrrr}\toprule
Model & Population & Pairs & $\Delta$RMSE & $\Delta r_{\mathcal A}$ & $\Delta$JS\\\midrule
Qwen & All & 51 & 0.075 & 0.299 & 0.00070\\
 & Matched & 24 & 0.165 & 0.219 & 0.00486\\
 & Strict & 7 & 0.024 & 0.043 & -0.00007\\
 & Norm near & 10 & 0.054 & 0.099 & -0.00006\\
SmolLM3 & All & 70 & 0.125 & 0.117 & 0.02009\\
 & Matched & 48 & 0.125 & 0.099 & 0.04925\\
 & Strict & 29 & 0.030 & 0.056 & 0.00016\\
 & Norm near & 28 & 0.076 & 0.076 & 0.00232\\
\bottomrule
\end{tabular}\end{table}

\subsection{Association Between Endpoint Interaction and Replay Error}
\label{sec:replay-association}
Absolute endpoint interaction and centered replay RMSE are strongly associated across all attempts, less strongly among strict successes. Although $I=d(a^*)$ and the target is excluded from replay, both metrics share baseline scores and embeddings. Neither is normalized by reference-effect magnitude. Restricting relative interaction via strict success may weaken associations. Pooled-method correlations are descriptive, not independent validation.

Spearman correlations $\rho_{\rm S}$ use average ranks for ties and 95\% percentile intervals from 10,000 task-stratified prompt-cluster bootstrap replicates (seed 80601). Replicates sample ten whole prompts per task with replacement from the full held-out set, including noncontributors, retaining eligible records with multiplicities. Undefined replicates are excluded, but none occurred. Table~\ref{tab:heldassoc} reports pooled correlations and corresponding confidence intervals. Prompt-cluster resampling preserves within-prompt dependence.

\begin{table}[!t]\centering\small
\caption{Spearman association of raw endpoint interaction magnitude with raw centered replay RMSE, with task-stratified prompt-cluster 95\% intervals.}
\label{tab:heldassoc}
\begin{tabular}{llrrrl}\toprule
Model & Population & Records & Prompts & $\rho_{\rm S}$ & 95\% CI\\\midrule
Qwen & All & 204 & 27 & 0.935 & [0.895, 0.959]\\
 & Matched & 119 & 22 & 0.962 & [0.928, 0.981]\\
 & Strict & 47 & 20 & 0.656 & [0.502, 0.795]\\
SmolLM3 & All & 280 & 25 & 0.892 & [0.867, 0.914]\\
 & Matched & 250 & 25 & 0.891 & [0.864, 0.915]\\
 & Strict & 95 & 23 & 0.435 & [0.298, 0.559]\\
\bottomrule
\end{tabular}\end{table}

\subsection{Disagreement Among Fidelity Measures}
\label{app:replay-disagreement}
Table~\ref{tab:constituentreplay} reports marginal medians of centered contrast and constituent-response errors. Differences between these medians cannot establish within-record cancellation.

\begin{table}[!t]\centering\small
\caption{Median per-record centered response errors across all primary held-out replay records, in nats. The contrast columns report mean absolute error (MAE) and maximum absolute error. The answer and foil columns provide additional post hoc descriptive summaries of constituent-response MAEs. All values are separate marginal medians.}
\label{tab:constituentreplay}
\begin{tabular}{llrrrr}\toprule
Model & Method & Contrast MAE & Contrast max. & Answer MAE & Foil MAE\\\midrule
Qwen & AM & 0.116 & 0.227 & 0.068 & 0.265\\
 & AM-B & 0.104 & 0.219 & 0.151 & 0.233\\
 & WL-OI & 0.092 & 0.188 & 0.146 & 0.169\\
 & CFAS-OI & 0.013 & 0.031 & 0.042 & 0.068\\
SmolLM3 & AM & 0.528 & 1.133 & 1.196 & 0.988\\
 & AM-B & 0.426 & 1.160 & 0.886 & 0.925\\
 & WL-OI & 0.163 & 0.293 & 0.979 & 0.984\\
 & CFAS-OI & 0.022 & 0.047 & 0.419 & 0.412\\
\bottomrule
\end{tabular}\end{table}

A post hoc strict SmolLM3 CFAS-OI example (parity prompt 44, layer 34, coordinate 4144, q05) had contrast MAE 0.018 nats across six interpolation clamp values despite answer/foil response MAEs of 3.383/3.370 nats. Replay interference was 0.003. Mean same-clamp JS was 0.646 nats, near $\log 2$.

A strict CFAS-OI success in Qwen for prompt \texttt{factual-40} (layer 35, coordinate 284, target q05) had normalized replay interference of 0.050 and mean JS divergence of 0.612 nats. A WL-OI joint match for prompt \texttt{binary-43} (layer 24, coordinate 1987, target q05) had normalized replay interference of 0.450 and mean JS divergence of 0.00051 nats. These examples illustrate different forms of disagreement across conditions and do not constitute a paired method comparison.

Among all 51 Qwen and 70 SmolLM3 paired conditions, CFAS-OI had lower scalar error but higher JS divergence in 18 Qwen and 24 SmolLM3 endpoint comparisons, and in 15 Qwen and 24 SmolLM3 replay comparisons. Higher scalar error but lower JS divergence occurred in 3 Qwen and 2 SmolLM3 endpoint comparisons, and in 5 Qwen and 3 SmolLM3 replay comparisons. Endpoint comparisons use controlled error and native next-token JS relative to the original target-clamped distribution. Replay uses interference and mean same-clamp JS. Exact ties are excluded from directional disagreement counts. Scalar agreement, even at additional replay clamp values, does not establish constituent-response or vocabulary agreement (Figure~\ref{fig:disagreement}).

\section{Held-Out Evaluation and Statistical Protocol}
\label{app:heldout}
\label{app:indprotocol}
\subsection{Frozen Protocol and Evaluation Coverage}
The recorded protocol reserves 30 prompts per model (ten per task), fixes development-selected coordinates, targets, methods, and configurations before held-out qualification, and fixes eligible conditions, prompt/seed assignments, evaluation rules, and primary analyses before optimization. Fingerprints establish artifact integrity but do not independently establish freeze timestamps.

Reproducing the inference and optimization experiments requires the specified model revisions, original execution settings, and reference inputs, including the SmolLM3 reference file.

Qualification uses reference measurements, not optimizer outcomes (Appendices~\ref{app:qualification} and \ref{app:dataset}, and Table~\ref{tab:appcoverage}). Within each model, methods share qualified conditions, a 480-unit combined ceiling, and realized relative norm bound 0.10. Of 120 Qwen and 100 SmolLM3 prospective conditions, 51 and 70 qualified (27 and 25 contributing prompts), yielding 484 valid primary evaluations at seed 17. Incomplete candidate audits (nine Qwen, five SmolLM3) did not disqualify earlier valid audits. Qualification exclusions differ from optimization failures. Qualified populations differ across models.

Qwen repeats qualified conditions from the prespecified first and last reserved prompts per task (manifest order) at seeds 41 and 89: ten conditions from five of six prompts, yielding 80 additional attempts but no new independent conditions.

\subsection{Research Questions and Estimands}
Research question 1 (RQ1) measures conditional controlled-fidelity failures. RQ2 compares WL-OI with AM-B. RQ3 compares CFAS-OI with WL-OI. RQ4 describes fidelity disagreement and RQ5 examines a secondary endpoint--replay association.

Let $\mathcal C$ denote qualified conditions in one model and $\mathcal C_m^{\mathrm{valid}}$ those with valid selected checkpoints for method $m$. Let $H_{im}$, $G_{im}$, and $S_{im}$ indicate activation match, joint success, and strict success, respectively. Strict success is nested within joint success. The joint-match failure fraction is
\[
\widehat f_m^{\mathrm{joint}}
=\frac{\sum_{i\in\mathcal C_m^{\mathrm{valid}}}(G_{im}-S_{im})}
       {\sum_{i\in\mathcal C_m^{\mathrm{valid}}}G_{im}}.
\]
With $T_{im}=\mathbf 1\{r_{t,im}<0.20\}$ indicating passage of the target-only check (Section~\ref{sec:measurement}), the fraction missed among failed joint matches is
\[
\widehat f_m^{\mathrm{miss}}=\frac{\sum_{i\in\mathcal C_m^{\mathrm{valid}}}(G_{im}-S_{im})T_{im}}
{\sum_{i\in\mathcal C_m^{\mathrm{valid}}}(G_{im}-S_{im})}.
\]
The activation-match failure fraction is
\[
\widehat f_m^{\mathrm{match}}
=\frac{\sum_{i\in\mathcal C_m^{\mathrm{valid}}} H_{im}F_{im}}
       {\sum_{i\in\mathcal C_m^{\mathrm{valid}}}H_{im}},
\qquad
F_{im}=\mathbf 1\{r_{c,im}>0.20\}.
\]
Fractions condition on realized matches, not all possible matched embeddings. Zero denominators are undefined. Invalid/unmeasurable records are reported separately. Target-only misses concern AM-B joint matches failing controlled fidelity.

For RQ2 and RQ3, $Y_{im}(W)$ indicates verified strict success by model-call horizon $W$, retained at later horizons. Success rates and ordered paired differences are
\[
\widehat p_m(W)=\frac{1}{|\mathcal C|}\sum_{i\in\mathcal C}Y_{im}(W),
\qquad
\widehat\Delta_{m_1,m_2}(W)
=\frac{1}{|\mathcal C|}\sum_{i\in\mathcal C}
[Y_{im_1}(W)-Y_{im_2}(W)].
\]
At every horizon, all qualified conditions receive equal weight, including conditions where neither method succeeds. Conditions without verified strict success receive zero credit. Prompt-cluster resampling preserves this condition-weighted estimand while accounting for within-prompt dependence.

\subsection{Uncertainty and Paired Tests}
\textbf{Confidence intervals.} Marginal 95\% percentile intervals use 10,000 task-stratified prompt-cluster bootstrap replicates (seed 80601). Sample ten prompts per task with replacement, including noncontributing prompts. Retain associated conditions and paired outcomes with multiplicities. Recompute statistics and denominators. Exclude and count undefined replicates. Intervals condition on selected models, tasks, coordinates, and targets.

\textbf{Directional tests.} Let $\mathcal P$ be contributing prompts and $\mathcal C_\pi$ the qualified conditions for prompt $\pi$. In 100,000 Monte Carlo replicates draw independent equiprobable signs $\xi_\pi^{(t)}\in\{-1,+1\}$. Prompt sums and resampled contrasts are
\[
Z_\pi=\sum_{i\in\mathcal C_\pi}[Y_{im_1}(480)-Y_{im_2}(480)],
\qquad
\widehat\Delta_{m_1,m_2}^{(t)}=\frac{1}{|\mathcal C|}\sum_{\pi\in\mathcal P}\xi_\pi^{(t)} Z_\pi.
\]
Zero sums are omitted from sign generation. The one-sided $p$-value is (count of contrasts at least as large as observed plus one)/100,001 (seed 80602). The tests assume joint sign-invariance under arbitrary fixed sign changes. This assumption is stronger than equality of expected success rates, and the tests do not arise from randomized method assignment. Holm correction covers RQ2 and RQ3 within each model. Intervals remain marginal.

\textbf{Sentiment-topic sensitivity.} Group positive/negative prompts within five topics, retaining individual prompts elsewhere and condition weighting. Marginal percentile intervals use 100,000 stratified bootstrap replicates (seed 80601), sampling five sentiment topics and ten prompts per other task with replacement. Exact one-sided sign flips operate on grouped sums under the corresponding joint sign-invariance assumption, with within-model Holm correction.

\begin{table}[!t]\centering\small
\caption{Primary paired contrasts and sentiment-topic sensitivity. Gains and marginal 95\% intervals are in percentage points. $p$-values are one-sided, with Holm correction within each model. Grouping does not change the point estimates.}
\label{tab:heldcontrastsfull}
\begin{tabular}{llrrrrrr}\toprule
& & & \multicolumn{3}{c}{Primary} & \multicolumn{2}{c}{Grouped}\\
\cmidrule(lr){4-6}\cmidrule(lr){7-8}
Model & RQ & Gain & 95\% CI & Raw $p$ & Holm $p$ & 95\% CI & Holm $p$\\\midrule
Qwen & RQ2 & 2.0 & $[-6.1,9.8]$ & 0.498 & 0.498 & $[-6.3,9.8]$ & 0.500\\
 & RQ3 & 35.3 & $[20.0,49.0]$ & 0.003 & 0.006 & $[20.8,48.9]$ & 0.009\\\midrule
SmolLM3 & RQ2 & 35.7 & $[25.7,45.5]$ & 0.00007 & 0.00014 & $[23.9,47.2]$ & 0.00085\\
 & RQ3 & 17.1 & $[2.8,31.5]$ & 0.028 & 0.028 & $[0.0,34.7]$ & 0.059\\\bottomrule
\end{tabular}\end{table}

Grouped AM-B joint-match failure intervals are $[54.5,84.0]\%$ for Qwen and $[72.1,91.2]\%$ for SmolLM3. The grouped analysis preserves support for Qwen RQ3 but weakens evidence for SmolLM3 RQ3 (interval reaches zero, Holm-adjusted $p=0.059$), without changing the observed gain. RQ2 remains supported in SmolLM3 and inconclusive in Qwen.

\subsection{Replay and Fidelity Disagreement}
RQ4 examines disagreement among activation, native-score, controlled, and constituent-response errors and next-token JS divergence. Replay includes all valid primary checkpoints, including endpoint failures. Native endpoint and same-clamp replay divergences differ. Empty regions are reported separately. Unmeasurable quantities remain missing. Constituent-response and regional analyses are post hoc descriptive (Appendices~\ref{app:replay} and \ref{app:replay-disagreement}).

RQ5 uses Spearman correlation of raw $|I|$ and centered replay RMSE. Additional associations use centered MAE and maximum error, normalized interaction and replay errors, and $r_{\mathcal A}$ against normalized controlled error or offset magnitude. Some share a baseline-offset component, normalization denominator, or both. Appendix~\ref{sec:replay-association} discusses these dependencies and the descriptive interpretation of pooled-method associations (Table~\ref{tab:heldassoc}).

\subsection{Supporting Results and Model-Call Accounting}
Table~\ref{tab:heldout} reports primary outcomes and median model-call units.

\begin{table}[!t]\centering\small
\caption{Controlled fidelity failures conditional on activation matching or joint success at the selected audited checkpoint. Intervals are task-stratified prompt-cluster bootstrap 95\% percentile intervals.}
\label{tab:conditionalfailures}
\begin{tabular}{lllrr}\toprule
Model & Method & Population & Failures & 95\% CI (\%)\\\midrule
Qwen & AM & Matched & 28/28 & [100.0,100.0]\\
 & AM & Joint & 0/0 & Undefined\\
 & AM-B & Matched & 24/33 & [58.1,87.0]\\
 & AM-B & Joint & 20/29 & [54.5,84.2]\\\midrule
SmolLM3 & AM & Matched & 67/67 & [100.0,100.0]\\
 & AM & Joint & 5/5 & [100.0,100.0]\\
 & AM-B & Matched & 56/67 & [74.1,92.4]\\
 & AM-B & Joint & 48/59 & [71.7,91.1]\\\bottomrule
\end{tabular}
\par\smallskip\footnotesize\raggedright Replicates with zero denominators are excluded from the corresponding conditional interval. The SmolLM3 AM joint-match fraction was defined in 9,887 of 10,000 replicates. All other nonempty populations had 10,000 defined replicates. Degenerate intervals reflect the observed bootstrap distribution rather than certainty about the population failure probability.
\end{table}

Table~\ref{tab:conditionalfailures} distinguishes activation and joint matching. CFAS-OI versus WL-OI discordances were 21:3 in Qwen and 19:7 in SmolLM3. WL-OI versus AM-B discordances were 3:2 and 26:1. Directional tests also depend on their distribution across prompts.

\begin{table}[!t]\centering\small
\caption{Fixed-checkpoint sensitivity with unchanged activation and native score checks. Counts show AM-B joint matches failing and CFAS-OI versus WL-OI successes. The last row applies 0.20 to each normalized discrepancy.}
\label{tab:cutoff-sensitivity}
\begin{tabular}{lrrrr}\toprule
& \multicolumn{2}{c}{Joint matches failing} & \multicolumn{2}{c}{Strict successes}\\
\cmidrule(lr){2-3}\cmidrule(lr){4-5}
Cutoff & Qwen & SmolLM3 & Qwen & SmolLM3\\\midrule
0.10 & 25/29 & 56/59 & 27 vs. 3 & 46 vs. 5 \\
0.15 & 23/29 & 52/59 & 28 vs. 7 & 48 vs. 16 \\
\textbf{0.20 (primary)} & 20/29 & 48/59 & 28 vs. 10 & 48 vs. 36 \\
0.25 & 18/29 & 47/59 & 28 vs. 13 & 48 vs. 38 \\
0.30 & 16/29 & 46/59 & 28 vs. 14 & 48 vs. 39 \\
0.20 each ($|O_0|$, $|I|$) & 19/29 & 46/59 & 28 vs. 10 & 48 vs. 38 \\
\bottomrule
\end{tabular}
\end{table}

Cutoff sensitivity reclassifies fixed checkpoints with unchanged activation/native-score checks, optimization, stopping, and checkpoint selection. The componentwise variant requires
\[
\frac{|O_0|}{|\tau_{\rm ref}|}\leq0.20,
\qquad
\frac{|I|}{|\tau_{\rm ref}|}\leq0.20,
\]
a weaker constraint than the primary combined threshold.

In Qwen, CFAS-OI and WL-OI achieved 0 and 5 strict successes by 180 model-call units, and 19 and 8 by 360 units, respectively. CFAS-OI used fewer median model-call units per attempt (428 versus 476) but more total units (20,038 versus 19,648). In SmolLM3, CFAS-OI reached 37 strict successes by 180 units, exceeding the 36 achieved by WL-OI under the full budget. At 360 units, the respective counts were 48 and 25. CFAS-OI used 12,973 total units compared with 24,398 for WL-OI, a reduction of 46.8\%, with median counts of 160 and 396. These totals include failed attempts but exclude calibration, shared reference preparation, and replay. Model-call counts do not establish equal runtime or floating-point expenditure.

Model-call horizon results use the same trajectories (Appendix~\ref{app:shared-audit}). Table~\ref{tab:heldcontrastsfull} reports paired RQ2/RQ3 differences and marginal intervals.

\begin{table}[!ht]\centering\small
\caption{Strict successes by selected neuron coordinate (L denotes layer and N denotes coordinate). The final column reports the CFAS-OI minus WL-OI success-rate difference in percentage points after removing that coordinate and all its associated target values.}
\label{tab:coordinatesensitivity}
\setlength{\tabcolsep}{3pt}
\begin{tabular}{llrrrrrr}\toprule
Model & Coordinate & Conditions & AM & AM-B & WL-OI & CFAS-OI & Gain (pp)\\\midrule
Qwen & Parity L35 N1483 & 14 & 0 & 0 & 1 & 14 & 13.5\\
 & Parity L24 N1987 & 7 & 0 & 0 & 1 & 2 & 38.6\\
 & Capital L24 N2070 & 9 & 0 & 5 & 5 & 2 & 50.0\\
 & Capital L35 N284 & 4 & 0 & 4 & 3 & 3 & 38.3\\
 & Sentiment L35 N9471 & 10 & 0 & 0 & 0 & 5 & 31.7\\
 & Sentiment L35 N1248 & 7 & 0 & 0 & 0 & 2 & 36.4\\\midrule
SmolLM3 & Parity L28 N5658 & 18 & 0 & 9 & 17 & 14 & 28.8\\
 & Parity L34 N4144 & 17 & 0 & 0 & 3 & 12 & 5.7\\
 & Capital L19 N7344 & 4 & 0 & 2 & 2 & 1 & 19.7\\
 & Capital L33 N8930 & 1 & 0 & 0 & 0 & 0 & 17.4\\
 & Sentiment L32 N5417 & 20 & 0 & 0 & 12 & 19 & 10.0\\
 & Sentiment L34 N8193 & 10 & 0 & 0 & 2 & 2 & 20.0\\\bottomrule
\end{tabular}\end{table}
\subsection{Task, Coordinate, and Seed Sensitivity}
In parity, capital recall, and sentiment order, strict counts were Qwen AM-B $(0,9,0)$, WL-OI $(2,8,0)$, CFAS-OI $(16,5,7)$, and SmolLM3 AM-B $(9,2,0)$, WL-OI $(20,2,14)$, CFAS-OI $(26,1,21)$. AM had no strict successes. Task denominators were $(21,13,17)$ and $(35,5,30)$, respectively. WL-OI exceeded CFAS-OI on both small capital-recall subsets.

Removing any selected coordinate and its associated target values leaves positive CFAS-OI minus WL-OI gains (Qwen/SmolLM3 minima 13.5/5.7 pp, see Table~\ref{tab:coordinatesensitivity}), but changes the evaluated population and does not establish robustness to arbitrary coordinates. Among jointly activation-matched pairs, median controlled-error differences (WL-OI minus CFAS-OI) were 0.319 (24 Qwen pairs) and 0.168 (48 SmolLM3 pairs). Norm-proximate subsets (Appendix~\ref{app:paired-replay}) yielded 0.140 (10 pairs) and 0.153 (28 pairs). These subsets condition on realized outcomes and do not impose identical norms.

On ten qualified Qwen conditions from the prespecified prompt subset, CFAS-OI strict successes were 7, 7, and 6 versus WL-OI's 3, 2, and 3 (seeds 17, 41, and 89). Task, coordinate, and seed sensitivities are descriptive. Repeated seeds and additional replay clamp values do not constitute independent prompts.

\section{Related Work}
\label{app:related}
\paragraph{Intervention fidelity and cancellation.}
A first-order decomposition shows how opposing contributions from complementary subspaces can inflate learned patch effects \citep{tanyel2026}. We instead optimize inputs under fixed neural clamps and use an exact finite decomposition into baseline offset and clamp-effect change. Successful interventions can recruit dormant pathways \citep{makelov2024}, although aspects of this interpretation have been challenged \citep{wu2024}. Representation divergence and hidden pathways further complicate mechanistic interpretation \citep{grant2026,liu2026}. Neither our scalar fidelity criterion nor a coordinate-level empirical clamp range establishes mechanistic equivalence or in-distribution representations.

\paragraph{Input optimization and steering.}
Feature adversaries and model metamers reproduce internal representations through input optimization \citep{sabour2016,feather2023}. Discrete prompt optimization can jointly target feature activation and fluency \citep{thompson2024}. Suppressing an internal readout need not reduce the corresponding behavioral score \citep{mody2026}. Activation interventions can also be learned to imitate prompting \citep{heyman2026}. We study the complementary problem of optimizing continuous prompt embeddings while holding the intervention coordinate and clamp values fixed. The distinction between computational-state and output control \citep{shih2026} motivates caution when interpreting scalar response agreement.

\paragraph{Causal evaluation.}
Causal abstraction evaluates interventional correspondence between causal models \citep{geiger2025}. Counterfactual distribution matching can guide internal steering \citep{bao2026}, while certified interventional fidelity provides statistical guarantees under specified input and intervention distributions \citep{asiaee2026}. Related studies of cross-model interoperability distinguish representational correspondence and native task competence from direct causal compatibility \citep{bagheri2026interoperability,bagheri2026nip}. We instead compare two inputs to one frozen model under shared clamps, without an abstraction map or statistical certification. Next-token distribution divergence is diagnostic, not an optimization objective.

\paragraph{Optimization and contribution.}
Our endpoint decomposition uses a standard additive interaction contrast \citep{vanderweele2014}. CFAS adapts established gradient projection and pseudoinverse techniques to reduce activation loss and controlled discrepancies. We formulate intervention fidelity for embedding matching, characterize cancellation empirically, and evaluate a corrective procedure against weighted-loss optimization with the same controlled targets and model-call ceiling. This comparison of complete optimization procedures does not establish mechanistic equivalence.

\end{document}

%% file: CFAS_Figure_1_Train.tex
\begin{figure}[!t]
  \centering
  \begin{minipage}{.93\linewidth}
    {\footnotesize\ttfamily\raggedright
      Question: What is the sentiment of this text?
      \textquotedbl The train journey was relaxing.\textquotedbl\\
      Choose exactly one answer: Negative or Positive.\\
      Answer:\par
    }
    \end{minipage}\par\medskip
  \resizebox{.93\linewidth}{!}{%
    \begin{tikzpicture}[
      x=4.2cm,y=.64cm,
      every node/.style={font=\small\sffamily}
    ]
      \definecolor{cfasOffsetBlue}{HTML}{315676}
      \definecolor{cfasEffectOrange}{HTML}{B66A25}
      \pgfmathsetmacro{\baselineOffset}{-0.3359375}
      \pgfmathsetmacro{\baselineInteraction}{0.34375}
      \pgfmathsetmacro{\baselineNet}{\baselineOffset+\baselineInteraction}
      \pgfmathsetmacro{\cfasOffset}{0.015625}
      \pgfmathsetmacro{\cfasInteraction}{0}
      \pgfmathsetmacro{\cfasNet}{\cfasOffset+\cfasInteraction}
      \node[anchor=east,inner xsep=0pt] at (-.44,2) {Baseline offset $O_0$};
      \node[anchor=east,inner xsep=0pt] at (-.44,1) {Interaction $I$};
      \node[anchor=east,inner xsep=0pt] at (-.44,0) {Target difference $R$};

      \foreach \panel/\panelLabel/\panelError in {0/Activation + score matching (AM-B)/73.7,1/CFAS-OI/1.7} {
        \begin{scope}[xshift={\panel*4.7cm}]
          \node[font=\small\sffamily\bfseries] at (0,2.77) {\panelLabel};
          \draw[gray!75,line width=.55pt] (0,-.44) -- (0,2.41);
          \draw[line width=.55pt] (-.40,-.44) -- (.40,-.44);
          \foreach \position/\ticktext in {-.4/-0.4,-.2/-0.2,0/0.0,.2/0.2,.4/0.4} {
            \draw[line width=.55pt] (\position,-.44) -- (\position,-.56);
            \node[below,inner ysep=2pt,font=\footnotesize\sffamily]
              at (\position,-.56) {$\ticktext$};
          }
          \node[below,font=\footnotesize\sffamily] at (0,-1.69)
            {Controlled error $r_c$: \panelError\%};
        \end{scope}
      }

      \fill[cfasOffsetBlue] (\baselineOffset,1.77) rectangle (0,2.23);
      \fill[cfasEffectOrange] (0,.77) rectangle (\baselineInteraction,1.23);
      \node[white] at ({\baselineOffset/2},2) {$-0.336$};
      \node[white] at ({\baselineInteraction/2},1) {$+0.344$};
      \fill[black!85] (\baselineNet,0) circle[radius=1.8pt];
      \node[anchor=west,inner xsep=4pt] at (\baselineNet,0) {$+0.008$};

      \begin{scope}[xshift=4.7cm]
        \fill[cfasOffsetBlue] (0,1.77) rectangle (\cfasOffset,2.23);
        \node[anchor=west,inner xsep=4pt] at (\cfasOffset,2) {$+0.016$};
        \draw[cfasEffectOrange,line width=.8pt] (\cfasInteraction,1) circle[radius=1.8pt];
        \node[anchor=west,inner xsep=4pt] at (\cfasInteraction,1) {$0.000$};
        \fill[black!85] (\cfasNet,0) circle[radius=1.8pt];
        \node[anchor=west,inner xsep=4pt] at (\cfasNet,0) {$+0.016$};
      \end{scope}

      \node[below,font=\footnotesize\sffamily] at (2.35cm,-1.12)
        {Controlled score difference (nats)};
    \end{tikzpicture}%
  }
  \caption{\textbf{Better target-score agreement can conceal worse clamp-effect agreement.}
  In this selected held-out SmolLM3-3B sentiment example, activation-and-score
  matching (AM-B) achieves a smaller target-score difference than the
  offset-and-interaction variant of causal fidelity-aware steering (CFAS-OI)
  because two large discrepancies nearly cancel. The baseline offset ($O_0$)
  is the edited-minus-original score difference at the shared baseline clamp,
  and the interaction ($I$) is the change in clamp effect. Their sum gives the
  target-score difference $R=O_0+I$. The normalized controlled error
  $r_c=(|O_0|+|I|)/|\tau_{\rm ref}|$ avoids cancellation, with a reference
  clamp-effect magnitude of 0.922 nats. CFAS-OI reduces this error from
  73.7\% to 1.7\%. The score is
  $\log P(\mathrm{Positive})-\log P(\mathrm{Negative})$.
  The example was selected to maximize the AM-B cancellation fraction among
  conditions satisfying the criteria in Appendix~\ref{app:cancellation}.}
  \label{fig:cancel}
\end{figure}